\documentclass[10pt,twocolumn,letterpaper]{article}
\usepackage[pagenumbers]{cvpr}
\usepackage{array,tabularx,colortbl,multirow}
\usepackage{stfloats}
\usepackage[above]{placeins}

\definecolor{crrrow}{RGB}{233,232,250}
\definecolor{crrscore}{RGB}{241,241,241}
\definecolor{cvprblue}{rgb}{0.21,0.49,0.74}
\usepackage[breaklinks,colorlinks,allcolors=cvprblue]{hyperref}
\hypersetup{
  pdftitle={R\texttwosuperior-VLA: From Post-training to Representation Repair for Driving VLAs},
  pdfauthor={Tian Zhang, Jiachun Shi, Hongrui Ye, Yusen Wang, Zengmao Wang, Qingping Zheng, Kaixuan Zhou, Chen Zhao, Yu Wu, Yadong Shao, Honglin Li, Rui Huang, Tao Chen},
  bookmarksnumbered=true
}

\title{R$^2$-VLA: From Post-training to Representation Repair for Driving VLAs}
\author{
  {\fontsize{10.95}{14}\selectfont Tian Zhang$^{1,*}$ \quad
   Jiachun Shi$^{1,*}$ \quad
   Hongrui Ye$^{1,*}$ \quad
   Yusen Wang$^{2}$ \quad
   Zengmao Wang$^{1,\dagger}$ \quad
   Qingping Zheng$^{3}$}\\[2pt]
  {\fontsize{10.95}{14}\selectfont Kaixuan Zhou$^{2,\ddagger}$ \quad
   Chen Zhao$^{1}$ \quad
   Yu Wu$^{2}$ \quad
   Yadong Shao$^{2}$ \quad
   Honglin Li$^{2}$ \quad
   Rui Huang$^{2}$ \quad
   Tao Chen$^{2}$}\\[5pt]
  {\normalsize $^{1}$Wuhan University, China \qquad
   $^{2}$Dongfeng Motor Corporation, China \qquad
   $^{3}$Xiamen University, China}\\[3pt]
  {\small $^{*}$Co-first authors (equal contribution) \qquad
   $^{\dagger}$Corresponding author \qquad
   $^{\ddagger}$Project leader}\\
  {\small\ttfamily\href{mailto:tianzhang@whu.edu.cn}{tianzhang@whu.edu.cn}}
}

\begin{document}
\maketitle

\begin{abstract}
Vision-Language-Action (VLA) models have emerged as a promising paradigm in trajectory planning for end-to-end autonomous driving, with post-training playing a key role in correcting planning failures. However, its effectiveness is constrained by substantial computational overhead and the high cost of collecting additional long-tail failure data. To address these challenges, we propose R$^2$-VLA, the first framework for efficient trajectory optimization through \textbf{R}epresentation \textbf{R}epair on intermediate VLA features. It leverages failure cases solely from existing training data while keeping the vision-language model (VLM) and action head completely frozen. Specifically, we first develop a Contrastive Repair Consolidation (CRC) module to construct a bank of repair operators that capture shared patterns across scenes. These operators are derived from feature shifts obtained by contrasting the base VLA’s failed trajectory predictions with corresponding ground-truth trajectories, using solely the existing training set. We then introduce Repair-Preview Routing (RPR), a lightweight routing network that selects an appropriate repair operator based on scene observations and trajectory previews. The selected operator is applied to the VLM representation, which is subsequently fed into the action head to generate the final trajectory. Extensive experiments on NAVSIM demonstrate that R$^2$-VLA boosts PDMS from 90.48 to 92.76 and ePDMS from 86.30 to 91.04, achieving an average gain of 47.9 points across 1,251 failure scenarios without fine-tuning either the VLM or the action head.

\end{abstract}

\section{Introduction}
\label{sec:introduction}

\begin{figure}[t]
    \centering
    \includegraphics[width=\linewidth]{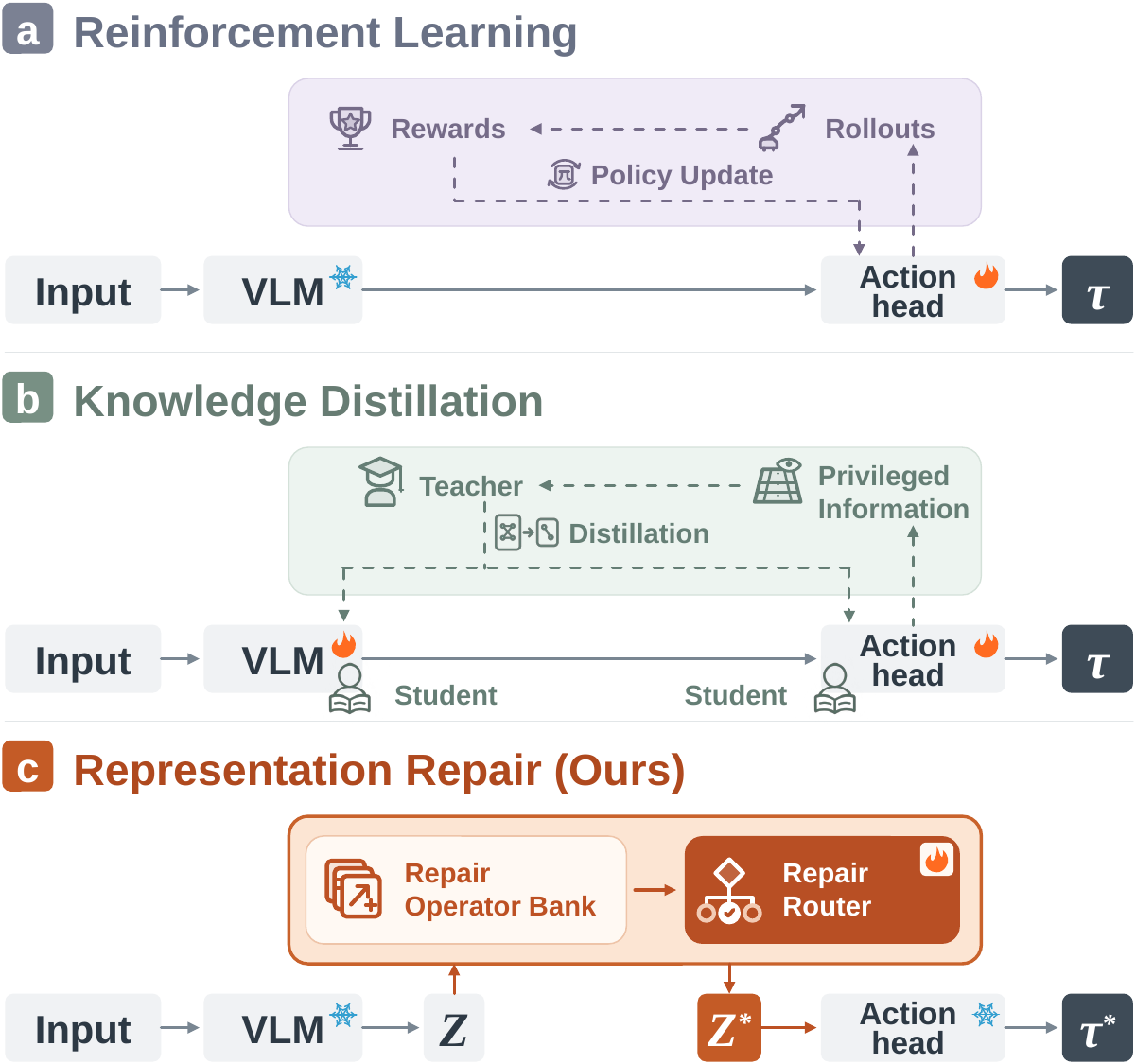}
    \caption{\textbf{Post-training versus Representation Repair.}
    (a) Reinforcement learning improves policy behavior in failure scenarios through reward-guided updates.
    (b) Knowledge distillation relies on a teacher model to transfer privileged information that helps improve performance in failure cases to a student model.
    (c) R$^2$-VLA mines the model's intrinsic failure-recovery capability at the representation level to construct repair operators. A learned routing module then enables cross-scene trajectory improvement while keeping the original model frozen and requiring no additional privileged information.}
    \label{fig:intervention_targets}
    \label{fig:intervention_comparison}
\end{figure}

Vision-language-action (VLA) models advance end-to-end autonomous driving by bridging visual understanding and linguistic reasoning with trajectory planning~\cite{shao2024lmdrive,sima2024drivelm,tian2025drivevlm,fu2025orion,renz2025simlingo}. Despite extensive imitation learning for VLA, serious planning failures still exist in long-tail cases~\cite{luo2026elfvla,gao2026takevla}.

To address this challenge, post-training has emerged as a crucial paradigm for enhancing VLA planning capabilities, primarily through reinforcement learning and knowledge distillation, as shown in Fig.~\ref{fig:intervention_targets}(a,b).
Reinforcement learning evaluates generated trajectories via driving rewards to update the policy~\cite{li2026recogdrive,zhou2025autovla}.
Repeated trajectory sampling, scoring, and optimization incur prohibitive computational overhead, while persistently unsuccessful rollouts yield little informative feedback~\cite{luo2026elfvla}.
Alternatively, knowledge distillation leverages privileged teacher models to supervise student features or action predictions~\cite{zhang2023cat,cao2026evodrivevla,luo2026reflectvla}, which requires costly privileged annotations and multi-stage training~\cite{chen2020learningbycheating,zhang2021roach}.
Both paradigms rely heavily on costly policy retraining and extra supervised signals, such as reward engineering or privileged annotations~\cite{bansal2019chauffeurnet,gao2026takevla}, which motivates us to explore a tuning-free alternative for the foundation model: \textit{leveraging existing driving experience to guide planning without updating the original VLA}.

Inspired by hidden-state interventions in language models~\cite{rimsky2024caa,wu2024reft}, multimodal models~\cite{parekh2025l2s}, and robotic VLAs~\cite{haon2025mechanistic}, we investigate whether representation repair can elicit the intrinsic planning capabilities of a frozen driving model. Since trajectory quality hinges heavily on the vision-language model (VLM) representations supplied to the action generator~\cite{li2026recogdrive,liao2025diffusiondrive}, we posit that planning failures stem primarily from suboptimal conditioning features rather than an inherent inability of the generator itself. Consequently, repairing these representations enables the same frozen generator to predict high-quality trajectories. Crucially, existing datasets inherently provide ground-truth trajectories in failure cases, offering direct supervision to derive representation repairs. However, extracting representation interventions that can be dynamically selected at inference time without future ground truth remains challenging.

In this paper, we propose R$^2$-VLA, a novel trajectory optimization framework that dynamically repairs planning representations while keeping the underlying vision-language action model frozen, as shown in Fig.~\ref{fig:intervention_targets}c. We first introduce Contrastive Repair Consolidation (CRC) by optimizing latent representations of failure cases using ground-truth trajectories to capture the essential feature shifts required for successful planning. In CRC, we contrast these repaired representations with their original suboptimal counterparts, and then a bank of repair operators is constructed by clustering these feature shifts. Then, we propose Repair Preview Routing (RPR) for operator selection. RPR trains a lightweight predictor to quickly preview trajectories caused by candidate repair schemes. Simultaneously, a dedicated routing module is trained to dynamically select the optimal repair operator based on scene observations and these previews. High-quality trajectories are generated from frozen action heads and the selected representation. Ultimately, R$^2$-VLA leverages the existing driving datasets to elicit the intrinsic planning capabilities of frozen VLAs. By restricting all parameter updates solely to the lightweight routing modules, our framework effectively obviates the need for computationally prohibitive retraining and privileged annotation. The main contributions can be summarized as:

\begin{itemize}
\item We propose R$^2$-VLA, a novel framework that improves failed driving plans through VLM representation repair, utilizing solely existing datasets while keeping the base model completely frozen.
\item We introduce Contrastive Repair Consolidation (CRC) to construct generalized repair operators, capturing the essential latent residuals of successful planning.
\item We train a Repair Preview Route (RPR) for dynamic, preview-guided selection of the repair operator. Extensive experiments on NAVSIM validate that the proposed method significantly outperforms the state-of-the-art methods.

\end{itemize}

\section{Related Work}
\label{sec:related_work}
\begin{figure*}[t]
  \centering
  \includegraphics[width=\textwidth]{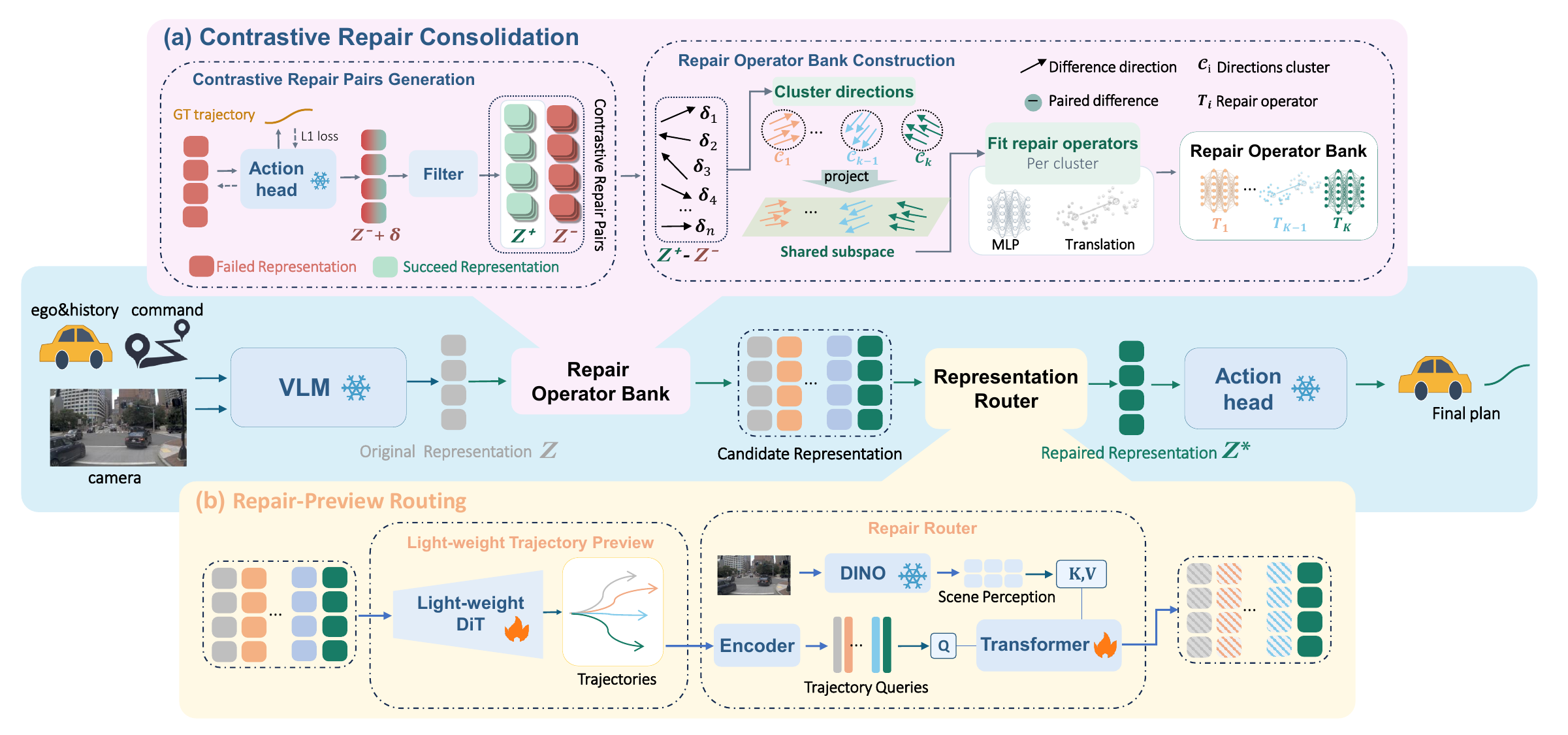}
  \caption{\textbf{R$^2$-VLA overview.} We use CRC to construct a bank of reusable repair operators, while RPR learns to select an appropriate repaired representation for each scene at inference time.
  \textbf{(a) CRC:} GT-guided optimization and filtering generate contrastive repair pairs; direction clustering and a shared subspace support per-cluster fitting of a repair operator bank.
  \textbf{(b) RPR:} Preview DiT generates trajectory previews, which a frozen Trajectory Encoder converts into trajectory queries. The Repair Router combines these queries with pretrained DINO scene perception to select a representation for the frozen action head.}
  \label{fig:r3_overview}
\end{figure*}

\subsection{Reinforcement Learning for Driving}
\label{sec:related_reward}

Reinforcement learning improves driving policies through reward feedback~\cite{li2026recogdrive,zhou2025autovla,li2026driver1}, including simulation-based refinement and diffusion-policy optimization~\cite{gao2026rad,liu2026reinforced,liang2026dichotomous}. ReCogDrive generates and scores multiple trajectories per policy update, incurring repeated denoising and evaluation.
Such computation can yield little progress on persistent failures: ELF-VLA reports uniformly zero-reward groups and introduces teacher-generated diagnoses and corrected trajectories to recover a learning signal~\cite{luo2026elfvla}.
Ordinary demonstrations underrepresent recovery behavior, motivating synthesized deviations in ChauffeurNet~\cite{bansal2019chauffeurnet}.
TakeVLA collects expert interventions online and reconstructs takeover scenarios for reinforcement fine-tuning~\cite{gao2026takevla}; DriveDPO constructs trajectory preferences from imitation similarity and safety evaluation~\cite{shang2025drivedpo}.
These strategies provide more informative supervision but require corrective-data construction or additional feedback generation alongside policy optimization.
R$^2$-VLA uses existing data and driving scores to construct repairs without updating the original policy.

\subsection{Knowledge Distillation for Driving}
\label{sec:related_parameter}

LBC and ROACH train privileged teachers using BEV inputs before supervising image-based students~\cite{chen2020learningbycheating,zhang2021roach}.
CaT aligns student features with privileged BEV representations~\cite{zhang2023cat}, while DriveAdapter and DistillDrive transfer privileged planning knowledge through adapters or planning targets~\cite{jia2023driveadapter,yu2025distilldrive}.
These pipelines require privileged scene information and teacher preparation, followed by student or adapter optimization.
VLM-AD adds teacher-generated reasoning and action annotations~\cite{xu2025vlmad}, DiMA jointly trains multimodal and visual planners~\cite{hegde2025dima}, and EvoDriveVLA uses future-aware trajectory supervision~\cite{cao2026evodrivevla}.
Reflect-VLA prepares a refinement-capable teacher through staged supervision and rejection sampling before on-policy self-distillation~\cite{luo2026reflectvla}.
Although these approaches can reduce manual annotation effort or RL computation, they still require additional data for teacher training and further optimization of the deployed student.
R$^2$-VLA instead constructs repairs from logged ground-truth (GT) trajectories without a separate privileged teacher; it trains auxiliary modules while keeping the original VLA frozen.

\subsection{Representation Intervention}
\label{sec:related_representation}

Hidden-state interventions in LLMs~\cite{turner2023actadd,rimsky2024caa,li2023iti,wu2024reft,lee2025cast} and VLMs~\cite{parekh2025l2s,zhao2026resot} motivate behavior control through intermediate representations.
Related studies extend this idea to robotic VLAs and driving~\cite{haon2025mechanistic,miao2026coast,hu2026lcs}.
Inspired by these works, R$^2$-VLA consolidates score-verified, same-scene corrections into cross-scene repair operators and selects them through trajectory previews.

\section{Method}
\label{sec:method}

\paragraph{Overview.}
We propose R$^2$-VLA to predict high-quality driving trajectories by repairing the planning representations fed to the action head. Formally, given the sensor input ${I}_{\mathrm{cam}}$, historical trajectories $H_{\mathrm{traj}}$, navigation commands $C_{\mathrm{nav}}$,
and ego status $S_{\mathrm{ego}}$~\cite{wang2026drivewla}, the driving VLA first provides a planning representation $Z\in \mathcal{R}^{l\times d}$ through the VLM, where $l$ is the number of tokens and $d$ is the feature dimension. Then the action head $G$ outputs the trajectory $\tau$ based on the planning representation $Z$, which can be formulated as
\begin{equation}
    Z
    = \text{VLM}\left(
        {I}_{\mathrm{cam}},
        H_{\mathrm{traj}},
        C_{\mathrm{nav}},
        S_{\mathrm{ego}}
    \right),\tau = G(Z)
    \label{eq:trajectory_generation}
\end{equation}
where $\tau
= (x_t, y_t, \theta_t)_{t=1}^{T}
\in \mathbb{R}^{T \times 3}$
denotes the predicted ego trajectory over the next $T$ time steps, with $(x_t, y_t)$ representing the ego position and $\theta_t$ the heading angle in the
current ego-centric coordinate frame. As outlined in Fig.~\ref{fig:r3_overview}, R$^2$-VLA consists of two core modules. Contrastive Repair Consolidation (CRC) extracts feature shifts from contrastive representation pairs to construct a repair operator bank. Then, Repair-Preview Routing (RPR) leverages scene perception and trajectory previews to dynamically select the most suitable repaired representation. We modify $Z$ while keeping the VLM and action head frozen; the repair changes the generator's conditioning rather than its parameters or the observed scene.

\subsection{Contrastive Repair Consolidation}
\label{sec:method_crc}

\paragraph{Contrastive Repair Pairs Generation.}
Given a failure case $i$ with a low simulated driving score, we denote its initial representation as $Z_i^-$. To repair this feature, we optimize a shared offset vector $\delta_i\in \mathcal{R}^{1\times d}$  for $l$ tokens in $Z_i^-$,  which is represented as
\begin{equation}
\label{eq:r3_gt_search}
\begin{aligned}
Z_i(\delta_i)&=Z_i^-+\delta^\top_i,\\
\min_\delta\quad
&\mathcal L_{\mathrm{traj}}\!\left(
G(Z_i(\delta_i)),\tau_i^{\mathrm{GT}}\right).
\end{aligned}
\end{equation}

We optimize the representation offset $\delta_i$ using the GT trajectory $\tau_i^{\mathrm{GT}}$ as supervision under the loss $\mathcal{L}_{\mathrm{traj}}$, while keeping the
action head frozen. The generated trajectories at
intermediate optimization steps are evaluated using
simulated driving scores. We select the representation with the highest score, retaining only candidates that satisfy the predefined quality threshold and yield a positive marginal gain over the original representation. Then, we can form a contrastive
repair pair $(Z_i^-, Z_i^+)$, where the original
representation $Z_i^-$ produces a low-quality trajectory and the repaired representation $Z_i^+$ yields a high-quality trajectory under the same frozen action head.

\paragraph{Repair Operator Bank Construction.}
To construct reusable repair operators, we identify recurring intrinsic repair through spherical \(K\)-means clustering for the normalized offset $\delta$. We regard that the pairs in each cluster have similar intrinsic repair, allowing each repair operator to specialize in a coherent repair manner.

In parallel, we extract a shared repair subspace to retain the dominant directions of the observed repair. Specifically, we use uncentered SVD on the normalized difference vectors and retain the top $r$ right singular vectors to form an orthonormal basis \(U\in\mathbb{R}^{d\times r}\). Normalization mitigates scale variations, while the resulting subspace captures the principal directions of repair. We then project  $\delta$ into this shared subspace for operator fitting. For each cluster $\mathcal{C}_k$, we fit a repair operator using the corresponding projected offsets, instantiated either as a static mean translation or an input-conditioned MLP. For the translation variant, we compute a unit-norm mean direction from the projected repair offsets within each cluster $\mathcal{C}_k$, yielding a prototype $c_k \in \mathbb{R}^r$. This separates the shared repair direction from the intervention magnitude, which is controlled by a separate scale factor \(\lambda\). The corresponding operator $T_k$ is defined as
\begin{equation}
\label{eq:r3_fixed_operator}
\delta_k=\lambda Uc_k,\qquad
T_k(Z)=Z+\delta_k^\top.
\end{equation}
For MLP-based operators, we learn subspace offsets from within-cluster paired differences. Details of operator fitting and scaling are provided in Appendix~\ref{sec:appendix_method_details}.

The resulting repair bank consists of $K$ cluster-specific operators and an identity operator ($T_0(Z)=Z$). The identity operator allows the model to preserve the original representation when no intervention is needed. Once constructed, all operator parameters remain fixed. Each operator is applied independently to the original representation $Z$, producing alternative repairs rather than cumulative edits. The repair bank is constructed exclusively from failure scenarios identified in the training set.

\subsection{Repair-Preview Routing}
\label{sec:method_rpr}
Since a shared operator may improve one scene while degrading another, RPR therefore previews the trajectory induced by each candidate representation $Z_k=T_k(Z)$ before committing to a final selection. A trajectory preview is adopted to avoid repeating the full action-head denoising process for every candidate.

\paragraph{Trajectory Preview.}
Evaluating all candidate repairs with the full action head $G$ requires repeated denoising and incurs substantial computational cost. To reduce this overhead, we introduce a \emph{light-weight DiT} that approximates the response of $G$ with fewer denoising steps. This model is initialized from an independent copy of $G$ and trained to match its final denoised states using a squared-error loss. Thus, the predicted trajectories serve as previews of how $G$ would respond to different repairs. After training, we freeze the \emph{light-weight DiT} and use the \emph{Trajectory Encoder} from DrivoR~\cite{kirby2026drivor} to convert its predicted trajectories into trajectory queries.

\begin{table*}[!t]
\centering
\caption{Comparison with state-of-the-art methods on the NAVSIM v1 with PDMS. Bold indicates the highest value in each metric.}
\label{tab:exp_navsim_v1}

\small
\setlength{\tabcolsep}{4pt}
\renewcommand{\arraystretch}{1.07}

\begin{tabularx}{\textwidth}{
@{}l
>{\centering\arraybackslash}p{68pt}
*{5}{>{\centering\arraybackslash}X}
>{\columncolor{crrscore}\centering\arraybackslash}p{38pt}
@{}
}
\toprule
\multirow{2}{*}{Method}
& \multirow{2}{*}{Venue}
& \multicolumn{6}{c}{Driving metrics $\uparrow$} \\
\cmidrule(lr){3-8}
& & NC & DAC & TTC & CF & EP & PDMS \\
\midrule

\multicolumn{8}{@{}l}{
\textit{Reinforcement Learning Methods}} \\
\midrule

AutoVLA~\cite{zhou2025autovla}
& NeurIPS'25
& 98.4 & 95.6 & 98.0 & 99.9
& 81.9 & 89.1 \\

ReCogDrive~\cite{li2026recogdrive}
& ICLR'26
& 97.9 & 97.3 & 94.9 & \textbf{100.0}
& 87.3 & 90.8 \\

ELF-VLA~\cite{luo2026elfvla}
& CVPR'26
& 98.9 & 98.1 & 96.0 & \textbf{100.0}
& 85.3 & 91.0 \\

DriveIK~\cite{park2026grounding}
& NeurIPS'26
& \textbf{99.1} & 97.8 & \textbf{99.1}
& 99.9 & 85.4 & 92.2 \\

\midrule
\multicolumn{8}{@{}l}{
\textit{Privileged Distillation Methods}} \\
\midrule

EvoDriveVLA~\cite{cao2026evodrivevla}
& arXiv'26
& 98.0 & 93.3 & 93.1 & \textbf{100.0}
& 81.1 & 85.3 \\

DistillDrive (Student)~\cite{yu2025distilldrive}
& ICCV'25
& 98.1 & 94.6 & 93.6 & \textbf{100.0}
& 81.0 & 86.2 \\

Reflect-VLA-2B~\cite{luo2026reflectvla}
& arXiv'26
& 98.9 & 97.0 & 96.3 & \textbf{100.0}
& 84.2 & 90.0 \\

\midrule
\multicolumn{8}{@{}l}{
\textit{Other Planning Methods}} \\
\midrule

DriveDreamer-Policy~\cite{zhou2026drivedreamerpolicy}
& NeurIPS'26
& 98.4 & 97.1 & 95.1 & \textbf{100.0}
& 83.5 & 89.2 \\

DriveVLA-W0~\cite{li2026drivevlaw0}
& ICLR'26
& 98.7 & 99.1 & 95.3 & 99.3
& 83.3 & 90.2 \\

ReflectDrive~\cite{li2026reflectdrive}
& ICLR'26
& 97.7 & \textbf{99.3} & 93.5 & \textbf{100.0}
& 86.9 & 91.1 \\

\midrule

Qwen3-VL-2B
& --
& 98.3 & 96.9 & 95.0
& \textbf{100.0} & 83.0 & 88.9 \\

\rowcolor{crrrow}
\textbf{R$^2$-VLA (Qwen3-VL-2B)}
& --
& 98.5 & 98.9 & 95.4
& \textbf{100.0} & 86.2 & 91.5 \\

\midrule

ReCogDrive-RL (local Base)
& --
& 98.1 & 97.7 & 95.1
& \textbf{100.0} & 85.8 & 90.5 \\

\rowcolor{crrrow}
\textbf{R$^2$-VLA (ReCogDrive)}
& --
& 98.7 & 99.0 & 96.2
& \textbf{100.0} & \textbf{88.3} & \textbf{92.8} \\

\bottomrule
\end{tabularx}
\end{table*}

\paragraph{Repair Router.}
Since a trajectory preview alone cannot fully determine the benefits of repair without environmental context, we adapt the Transformer decoder of DrivoR~\cite{kirby2026drivor} to jointly reason over candidate previews and visual scene perception. Specifically, self-attention layers model relationships among the trajectory queries, whereas cross-attention conditions their evaluation on holistic scene perception extracted by a frozen, pretrained DINOv2 encoder~\cite{oquab2024dinov2}.

For each candidate, the router predicts six driving score components, indexed by $h\in\{1,\ldots,6\}$: no-at-fault collision (NC), drivable-area compliance (DAC), time-to-collision (TTC), ego progress (EP), driving-direction compliance (DDC), and comfort (C, referred to as history comfort in v2). These predicted sub-scores are subsequently aggregated into a scalar meta-score $u$ via the fixed formulation detailed in Appendix~\ref{sec:appendix_method_details} to guide repair selection.

We train the router using candidate trajectory previews and scene features as inputs. For each candidate $k$, sub-score labels $y_k^h$ and gain $g_k$ relative to identity are obtained by scoring full trajectories generated by the frozen action head under the corresponding repair. Following DrivoR~\cite{kirby2026drivor}, binary cross-entropy supervises sub-score prediction, while gain-weighted pairwise ranking aligns the predicted meta-scores with measured improvements. For a single scene, the objective is
\begin{equation}
\label{eq:r3_router_loss}
\begin{aligned}
\mathcal L_{\mathrm{route}}&=\mathcal L_{\mathrm{comp}}+\mathcal L_{\mathrm{rank}},\\
\mathcal L_{\mathrm{comp}}&=\mathbb E_{k,h}\operatorname{BCE}(p_k^h,y_k^h),\\
\mathcal L_{\mathrm{rank}}&=\sum_{g_j>g_k}w_{jk}\log\!\left(1+e^{u_k-u_j}\right),
\end{aligned}
\end{equation}
where $p_k^h$ denotes the predicted score for component $h$, and $u_k$ is the meta-score of candidate $k$. Each pair with unequal gains contributes once, with $j$ denoting the better candidate and $w_{jk}\propto g_j-g_k$ emphasizing larger gain differences. Training averages this objective over scenes; label definitions and the fixed training set weight normalization are given in Appendix~\ref{sec:appendix_method_details}.

At inference, the router evaluates all candidates, including the identity operator, and selects the one with the highest predicted meta-score, which can be represented as
\begin{equation}
\label{eq}
k^\star=\arg\max_{0\leq k\leq K}u_k,\qquad
\tau^\star=G(T_{k^\star}(Z)).
\end{equation}
The selected representation is then passed to the original frozen action head $G$ to predict the final trajectory. Crucially, these previews serve solely as proxies for comparing candidate repairs, and they are neither executed directly nor reused as generation prefixes. By decoupling candidate evaluation, our pipeline requires only a single full action-head rollout per scene.

\section{Experiments}
\label{sec:experiments}

\subsection{Experimental Setup}
\label{sec:exp_setup}

\paragraph{Benchmarks and baselines.}
We evaluate 12,146 \texttt{navtest} scenes using PDMS on NAVSIM v1 and single-stage ePDMS on NAVSIM v2~\cite{dauner2024navsim,cao2025pseudosimulation}. Scores are reported on a 0--100 scale and averaged over five action-noise streams. Our base policies are ReCogDrive-RL for NAVSIM v1 and ReCogDrive-IL for NAVSIM v2~\cite{li2026recogdrive}, both using an InternVL3-2B backbone. A separate repair bank and auxiliary modules are constructed for each frozen policy. We also evaluate a Qwen3-VL-2B configuration with a flow-matching head following DriveDreamer-Policy~\cite{zhou2026drivedreamerpolicy}. External results come from the respective papers; local comparisons use matched evaluation.

\paragraph{Implementation and evaluation.}
Unless otherwise stated, analyses use ReCogDrive-IL on NAVSIM v2 with a single front camera, $K=32$ repair operators plus identity, $r=48$, and $\lambda=1$; ReCogDrive-RL/v1 uses $\lambda=1.5$. GT-guided search on the training set yields 2,386 accepted pairs from 3,926 scenes with baseline scores below 70. Acceptance requires a repaired score above 90 and a positive marginal gain. Both the light-weight DiT and the router are trained for four epochs using NAVSIM \texttt{navtrain} data. Repair variants reuse one routing decision per scene across five noise streams. Final trajectories come from the original action head, and the complete score is recomputed after selection, including adjacent-plan consistency on v2. GT trajectories and benchmark scores are used only offline, not as routing inputs at inference. Additional implementation details appear in Appendix~\ref{sec:appendix_method_details}.

\subsection{Planning Performance}
\label{sec:exp_main}

\begin{table*}[t]
\centering
\caption{Comparison with state-of-the-art methods on the NAVSIM v2 with ePDMS. Bold indicates the highest value in each metric.}
\label{tab:exp_navsim_v2}

\small
\setlength{\tabcolsep}{3pt}
\renewcommand{\arraystretch}{1.07}

\begin{tabularx}{\textwidth}{
@{}l
>{\centering\arraybackslash}p{65pt}
*{9}{>{\centering\arraybackslash}X}
>{\columncolor{crrscore}\centering\arraybackslash}p{39pt}
@{}
}
\toprule
Method & Venue
& NC$\uparrow$
& DAC$\uparrow$
& DDC$\uparrow$
& TLC$\uparrow$
& EP$\uparrow$
& TTC$\uparrow$
& LK$\uparrow$
& HC$\uparrow$
& EC$\uparrow$
& ePDMS$\uparrow$ \\

\midrule
\multicolumn{12}{@{}l}{
\textit{Reinforcement Learning Methods}} \\
\midrule

ELF-VLA~\cite{luo2026elfvla}
& CVPR'26
& 98.9 & 98.1 & 99.4 & 99.8
& 88.5 & 98.4 & 96.9 & 98.3
& 87.2 & 87.1 \\

DriveFine~\cite{dang2026drivefine}
& ECCV'26
& 98.7 & 97.3 & 99.5 & 99.8
& 88.7 & 97.8 & 97.7 & \textbf{98.4}
& 83.8 & 89.7 \\

DriveIK~\cite{park2026grounding}
& NeurIPS'26
& \textbf{99.2} & 97.8 & 99.5 & \textbf{99.9}
& 88.4 & \textbf{99.2} & 97.4 & 98.2
& 81.3 & 90.6 \\

\midrule
\multicolumn{12}{@{}l}{
\textit{Privileged Distillation Methods}} \\
\midrule

Reflect-VLA-2B~\cite{luo2026reflectvla}
& arXiv'26
& 98.9 & 97.0 & 99.3 & 99.7
& 88.1 & 98.4 & 96.5 & \textbf{98.4}
& 86.8 & 89.5 \\

\midrule
\multicolumn{12}{@{}l}{
\textit{Other Planning Methods}} \\
\midrule

DriveVLA-W0~\cite{li2026drivevlaw0}
& ICLR'26
& 98.5 & \textbf{99.1} & 98.0 & 99.7
& 86.4 & 98.1 & 93.2 & 97.9
& 58.9 & 86.1 \\

DriveDreamer-Policy~\cite{zhou2026drivedreamerpolicy}
& NeurIPS'26
& 98.4 & 97.1 & 99.5 & \textbf{99.9}
& 87.9 & 97.7 & 97.6 & 98.3
& 79.4 & 88.7 \\

DriveVLA-M0~\cite{xing2026drivevlam0}
& \mbox{ACM MM'26}
& 98.0 & 97.9 & 99.6 & 99.5
& \textbf{89.7} & 97.9 & 96.3 & 98.2
& 75.5 & 88.9 \\

\midrule

Qwen3-VL
& --
& 98.3 & 96.9 & 99.5 & \textbf{99.9}
& 87.7 & 97.6 & 97.2 & 98.3
& 79.1 & 88.2 \\

\rowcolor{crrrow}
\textbf{R$^2$-VLA (Qwen3-VL)}
& --
& 98.5 & 98.9 & 99.6 & \textbf{99.9}
& 88.4 & 98.0 & 96.8 & 98.3
& 77.3 & 90.3 \\

\midrule

ReCogDrive-IL (local Base)
& --
& 98.0 & 94.5 & 99.4 & 99.8
& 87.2 & 97.3 & 97.1 & 98.3
& 86.1 & 86.3 \\

\rowcolor{crrrow}
\textbf{R$^2$-VLA (ReCogDrive)}
& --
& 98.9 & 98.6 & \textbf{99.7} & 99.8
& 87.9 & 98.5 & 96.5 & 98.3
& 84.9 & \textbf{91.0} \\

\bottomrule
\end{tabularx}
\end{table*}

\paragraph{NAVSIM v1.}
Table~\ref{tab:exp_navsim_v1} compares R$^2$-VLA with reinforcement learning, privileged distillation, and other planning methods. R$^2$-VLA raises ReCogDrive-RL from 90.48 to 92.76 PDMS (+2.28), exceeding the reported DriveIK (92.2), ELF-VLA (91.0), and ReflectDrive (91.1) scores. ELF-VLA fine-tunes an 8B VLA using failure feedback, while ReflectDrive revises unsafe tokens through iterative discrete-diffusion regeneration. Our method instead repairs the VLM representation without updating the original policy. Ego progress increases from 85.8 to 88.3, alongside improved collision and road compliance, rather than trading progress for more conservative behavior. On Qwen3-VL with a flow-matching head, PDMS also improves from 88.90 to 91.45 (+2.55).

\paragraph{NAVSIM v2.}
Table~\ref{tab:exp_navsim_v2} shows that R$^2$-VLA improves ReCogDrive-IL from 86.30 to 91.04 ePDMS (+4.74), compared with 90.6 for DriveIK, 89.7 for DriveFine, and 87.1 for ELF-VLA. Drivable-area compliance increases from 94.5 to 98.6, while collision and time-to-collision scores also improve. DriveVLA-M0 (88.9) uses memory retrieval and LoRA-based test-time adaptation; R$^2$-VLA selects representation repairs without test-time gradient updates. With Qwen3-VL and flow matching, ePDMS increases from 88.24 to 90.29 (+2.05).

Together, these results support representation repair across both VLM backbones and IL/RL training stages. Each configuration uses its own repair bank and auxiliary modules, so these experiments evaluate the applicability of the framework rather than direct transfer of a single learned bank. Local comparisons measure improvements over the corresponding frozen baseline.

\subsection{Ablation Studies}
\label{sec:exp_ablation}

\begin{table}[!t]
\centering
\caption{\textbf{Module combinations on NAVSIM v2.}
Bold marks replacements; $+$ joins stages.
Rand: random; diff: differences; RandGrp: random grouping; R$^2$Sub/RandSub: learned/random subspace; Preview/Router: Preview DiT/Repair Router.
DrivoR scorer uses pretrained weights without adaptation.
$G(33)$ denotes full generation for all 33 CRC candidates.
Failure Gain averages gains on Base$<70$ scenes.
A1--A2 and B1--B3 report three-seed means.
$\S$: official v2 DrivoR scorer with four cameras.}
\label{tab:exp_ablation}

\small
\setlength{\tabcolsep}{2pt}
\renewcommand{\arraystretch}{1.12}
\begin{tabularx}{\linewidth}{@{}c>{\raggedright\arraybackslash}Xcc@{}}
\toprule
ID & Combination & ePDMS$\uparrow$ & \shortstack{Failure\\Gain$\uparrow$} \\
\midrule
\multicolumn{4}{@{}l}{\textit{A. CRC/RPR module comparisons}} \\
A1 & \textbf{Rand-operator bank} $+$ RPR
& 88.81 & +25.22 \\
A2 & CRC $+$ \textbf{Rand selection}
& 84.22 & +11.28 \\
A3$^\S$ & CRC $+$ \textbf{$G(33)$ $+$ DrivoR scorer}
& 89.35 & +47.33 \\
\midrule
\multicolumn{4}{@{}l}{\textit{B. CRC components; full RPR retained}} \\
B1 & \textbf{Rand diff} $+$ cluster $+$ R$^2$Sub $+$ RPR
& 88.62 & +21.48 \\
B2 & Pair diff $+$ \textbf{RandGrp} $+$ R$^2$Sub $+$ RPR
& 90.37 & +41.07 \\
B3 & Pair diff $+$ cluster $+$ \textbf{RandSub} $+$ RPR
& 89.68 & +32.69 \\
\midrule
\multicolumn{4}{@{}l}{\textit{C. RPR components; full CRC retained}} \\
C1 & CRC $+$ Router (\textbf{w/o Preview})
& 89.03 & +39.86 \\
C2 & CRC $+$ Preview $+$ \textbf{DrivoR scorer}
& 88.80 & +46.49 \\
\midrule
\rowcolor{crrrow}
Full & CRC $+$ RPR (R$^2$-VLA)
& \textbf{91.04} & \textbf{+47.87} \\
\bottomrule
\end{tabularx}
\end{table}

\paragraph{Module combinations.}
Table~\ref{tab:exp_ablation} compares alternatives to CRC and RPR (Group A) and their internal components (Groups B and C). All configurations use 33 candidates and the same frozen base policy. For replacement banks, candidate feedback is regenerated and the affected preview/router is retrained. Failure Gain is measured on the same scenes with baseline scores below 70, allowing recovery to be compared separately from overall performance. Appendix~\ref{sec:appendix_additional_experiments} provides detailed protocols.

\paragraph{A. CRC/RPR module comparisons.}
A1 replaces CRC with random repair operators while retaining RPR, achieving 88.81 ePDMS. A2 retains CRC but randomly selects among the repairs and identity, yielding 84.22, below Base (86.30). Thus, useful candidate repairs alone do not ensure an overall gain; selection must also avoid harmful interventions. A3 fully decodes all repair candidates and selects among them using the official four-camera DrivoR scorer, reaching 89.35 ePDMS. Despite using complete trajectories and additional camera inputs, this alternative remains 1.69 points below the full method. Its failure recovery does not translate into the same overall score, indicating that recovery and preservation of higher-scoring plans must be considered together. RPR better balances these objectives without fully decoding every candidate.

\paragraph{B. CRC components with full RPR.}
B1 replaces the GT-guided, score-filtered pair differences with random differences at the same source scenes. B2 preserves the repair differences and learned subspace but assigns pairs randomly to 32 groups. B3 retains the pair differences and clusters but uses a random orthonormal 48-dimensional subspace at the same offset RMS. Each control refits the affected operators and retains RPR. B1--B3 achieve 88.62, 90.37, and 89.68 ePDMS, respectively. B2 still benefits from score-verified repair information despite random grouping. Direction-based clustering further consolidates similar corrections into pattern-specific operators, adding 0.67 points over B2. The lower scores of B1 and B3 also support the use of informative differences and a learned repair subspace. Clustering therefore organizes useful repair information rather than creating it from otherwise uninformative offsets. Further results on bank size and subspace dimensionality appear in Appendix~\ref{sec:appendix_sensitivity}.

\paragraph{C. RPR components with full CRC.}
C1 replaces Preview DiT with a direct readout trained on the same trajectory targets and retrains the router, reaching 89.03 ePDMS. C2 retains Preview DiT but uses the pretrained DrivoR scorer without adapting its Transformer or six heads, reaching 88.80. The C1 comparison supports the distilled preview as a more useful source of candidate behavior information for repair selection. C2 achieves a failure gain close to the full method (46.49 versus 47.87) but loses 2.24 points overall. Most of this gap arises on scenes with baseline scores of at least 70. Router adaptation therefore helps distinguish beneficial repairs from unnecessary changes, rather than merely finding candidates that recover failed plans.

\begin{table}[!htbp]
\centering
\caption{\textbf{Repair-pair availability on IL/v2.}
Only repair pairs for constructing the bank are reduced; predictor and router training data stay fixed. Each subset rebuilds its basis and operators. The shaded row is the full-data setting. Values are ePDMS $\uparrow$.}
\label{tab:exp_pair_data}
\small
\setlength{\tabcolsep}{4pt}
\renewcommand{\arraystretch}{1.08}
\begin{tabularx}{\linewidth}{@{}Xrrrr@{}}
\toprule
Fraction & Pairs & $K=4$ & $K=8$ & $K=32$ \\
\midrule
25\% & 597 & 90.06 & 90.62 & 91.04 \\
50\% & 1,193 & 90.26 & 90.50 & 91.03 \\
75\% & 1,790 & 90.22 & 90.63 & 91.04 \\
\rowcolor{crrrow}
100\% & 2,386 & 90.25 & 90.64 & 91.04 \\
\bottomrule
\end{tabularx}
\end{table}

\paragraph{How many repair pairs are needed?}
Table~\ref{tab:exp_pair_data} reduces only the contrastive pairs used for bank construction; preview and router training sets remain fixed. Each subset refits the shared basis and operators. With $K=32$, 597 pairs (25\%) achieve 91.04 ePDMS, matching all 2,386 pairs at the reported precision. Performance remains between 91.03 and 91.04 across the four fractions, suggesting that recurring corrections can be consolidated from a subset of the discovered repairs. Larger banks outperform smaller ones at every fraction, supporting the value of representing diverse repair directions. These results concern bank construction, not the total data required by the framework. All pairs come from failures in the original training set, with no additional driving data collection.

\subsection{Failure Repair and Shared Repair Patterns}
\label{sec:exp_recovery}

\begin{figure*}[!t]
    \centering
    \includegraphics[width=\textwidth]{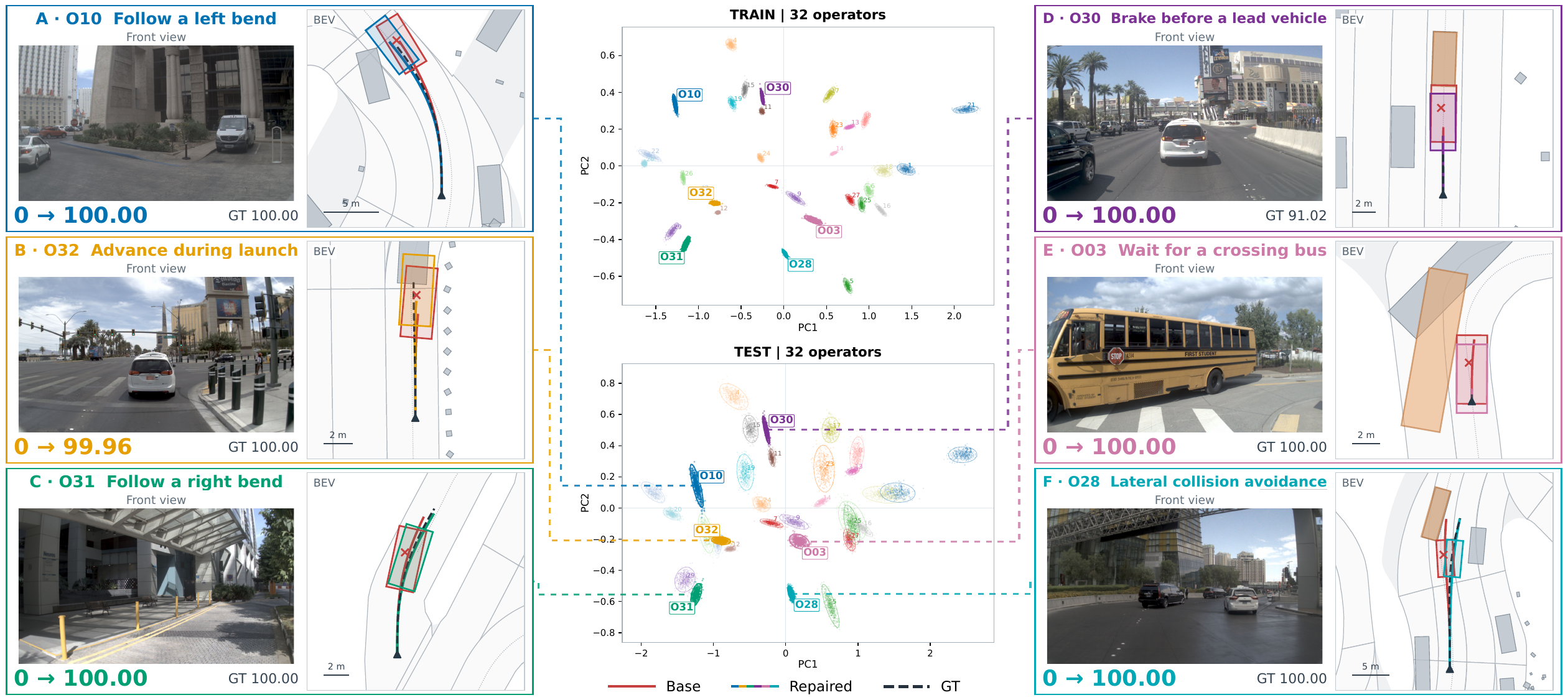}
    \caption{\textbf{Shared operator structure and scene-dependent repairs.}
    Center: session-bootstrap estimates of mean operator effects on the training set (top) and test set (bottom) in PCA coordinates fitted on the training set; ellipses mark 95\% covariance contours (axis ranges differ).
    Links show six test repairs selected by RPR.
    BEVs compare Base (red), repaired (operator color), and GT (dark dashed) trajectories; outlines mark the first Base failure time.
    Scores give Base-to-repair ePDMS and GT for the displayed sample.}
    \label{fig:operator_repair_cases}
\end{figure*}
\begin{table}[!htbp]
\centering
\caption{\textbf{Recovery and regressions on IL/v2.}
Groups use Base ePDMS averaged over five noise streams; bold marks the higher mean score.
Right: row-normalized percentages in the repaired-score bands, also using five-noise means; 70 and 90 belong to the middle band.
Overall uses all scenes.
Among scenes with Base$>90$, 42.57\% (3,513/8,252) further increase their mean score.}
\label{tab:exp_recovery}
\small
\setlength{\tabcolsep}{2pt}
\renewcommand{\arraystretch}{1.08}
\begin{tabularx}{\linewidth}{@{}>{\raggedright\arraybackslash}Xcc>{\columncolor{crrrow}}ccccc@{}}
\toprule
\multirow{2}{*}{\shortstack[l]{Base\\score}} & \multirow{2}{*}{Scenes} & \multirow{2}{*}{Base} & \multirow{2}{*}{R$^2$-VLA} & \multirow{2}{*}{$\Delta$} & \multicolumn{3}{c}{After repair (\%)} \\
\cmidrule(lr){6-8}
& & & & & $<70$ & $70$--$90$ & $>90$ \\
\midrule
$<70$ & 1,251 & 20.01 & \textbf{67.87} & +47.87 & 34.85 & 25.18 & 39.97 \\
$70$--$90$ & 2,643 & 84.64 & \textbf{85.72} & +1.08 & 2.72 & 73.17 & 24.10 \\
$>90$ & 8,252 & \textbf{96.88} & 96.25 & $-0.63$ & 0.50 & 5.85 & 93.65 \\
\midrule
Overall & 12,146 & 86.30 & \textbf{91.04} & +4.74 & 4.52 & 22.49 & 72.99 \\
\bottomrule
\end{tabularx}
\end{table}

\paragraph{Where do the gains come from?}
Table~\ref{tab:exp_recovery} groups test scenes by their baseline scores, averaged over five noise streams. For the 1,251 scenes below 70, mean ePDMS increases from 20.01 to 67.87 (+47.87). After repair, 65.15\% leave the low-score band and 39.97\% exceed 90. Although this group contains only 10.3\% of the test set, it contributes approximately +4.93 points to the overall mean. Meanwhile, 93.65\% of initially high-scoring scenes remain above 90, and 42.57\% improve further. Their mean decreases by 0.63 points, indicating that preservation is strong but not guaranteed. Overall, the proportion of scenes below 70 falls from 10.30\% to 4.52\%, and mean ePDMS rises by 4.74 points. The gain is therefore driven by failure recovery while most high-quality planning outcomes are retained.

\paragraph{Shared patterns across scenes.}
Figure~\ref{fig:operator_repair_cases} relates the mean behavioral effects of 32 operators to six test repairs selected by RPR. The broad arrangement of operator effects persists between the training and test sets in the same training-fitted PCA coordinates, suggesting recurring behavioral tendencies. The bootstrap ellipses describe uncertainty in mean effects, not the variability of individual scene responses. The six examples recover turning, progress, following-distance, and lateral-avoidance failures, raising trajectory scores from zero to 99.96--100. A shared offset nevertheless need not produce a fixed trajectory change: O30 has little average effect on forward displacement in the test set, yet reduces the 4\,s displacement by 0.87\,m in case D. This supports reusable repair patterns with scene-dependent effects, motivating preview-based selection rather than fixed semantic labels. Appendix~\ref{sec:appendix_additional_experiments} provides further case analysis.

\subsection{Inference and Training Cost}
\label{sec:exp_cost}

\paragraph{Inference cost.}
On a PPU-ZW810E, R$^2$-VLA increases median latency from 490.07 to 500.70\,ms (+10.63\,ms, 2.2\%), with computation rising from 15.31 to 15.86 TFLOPs per request. Measurements use raw-image, batch-one inference over 128 scenes, with 32 warm-ups and five repetitions. Preview DiT evaluates all 33 candidates in three denoising steps, while only the selected representation undergoes full five-step generation. Candidate evaluation shares scene features and cached conditioning computations. Both deployments are engineering-optimized; R$^2$-VLA additionally uses execution-graph replay and overlapping scene encoding. Appendix~\ref{sec:appendix_additional_experiments} reports timing boundaries and component costs.

\paragraph{Training cost.}
R$^2$-VLA trains 39.54M auxiliary parameters: 33.74M in Preview DiT and its noise adapter, and 5.80M in the router and scoring heads. The original VLM and action head remain frozen. Four epochs of auxiliary training require an estimated 369.19 PFLOPs. All repair pairs and supervision use existing training data, without additional driving logs or recovery demonstrations.

\section{Conclusion}
\label{sec:conclusion}

In this paper, we presented R$^2$-VLA, a trajectory optimization framework that improves failed driving plans through intermediate representation repair without fine-tuning the original VLM or action head. Rather than relying on repeated policy updates or additional privileged teachers, R$^2$-VLA exploits existing driving logs to recover planning capabilities within a frozen VLA. Specifically, CRC consolidates ground-truth-guided, behavior-verified representation shifts into a bank of low-dimensional repair operators. RPR selects appropriate repairs using scene observations and few-step trajectory previews, while the original action head generates the final trajectories. Experiments on NAVSIM demonstrate consistent improvements across IL- and RL-trained baselines, with an average gain of 47.9 points on 1,251 initially low-scoring scenes. These results highlight representation repair as an effective alternative to further policy optimization for recovering failed driving plans.

\paragraph{Limitations.}
R$^2$-VLA currently selects a single repair operator from a fixed bank. While this design enables efficient routing, it does not explicitly support combining multiple operators or adapting repair strengths to individual scenes. Exploring more flexible representation interventions is a promising direction for future work.

\section*{LLM Usage Statement}

Generative AI tools were used to assist with literature reviews, language polishing, and code review. The authors are responsible for the final text, mathematical claims, citations, and experimental records.

\begingroup
\small
\pdfbookmark[1]{References}{references}

\endgroup

\clearpage
\appendix
\setcounter{table}{0}
\setcounter{figure}{0}
\setcounter{equation}{0}
\renewcommand{\thetable}{S\arabic{table}}
\renewcommand{\thefigure}{S\arabic{figure}}
\renewcommand{\theequation}{S\arabic{equation}}

\renewcommand{\theHtable}{supp.\arabic{table}}
\renewcommand{\theHfigure}{supp.\arabic{figure}}
\renewcommand{\theHequation}{supp.\arabic{equation}}

\section{Repair Construction and Training Details}
\label{sec:appendix_method_details}

This appendix specifies the construction and learning objectives of R$^2$-VLA. The original VLM, projection module, and action head remain frozen throughout. We first construct the repair bank, then train Preview DiT, and finally freeze both to train the Repair Router. Appendix~\ref{sec:appendix_sensitivity} collects the numerical configurations.

\subsection{GT-Guided Repair Discovery}
\label{sec:appendix_pairs}

\paragraph{A shared offset for each training failure.}
Let $m_i\in\{0,1\}^{l}$ identify the valid tokens in $Z_i^-\in\mathbb R^{l\times d}$. The broadcast intervention in Eq.~\ref{eq:r3_gt_search} is implemented as
\begin{equation}
\label{eq:supp_search_budget}
\begin{aligned}
Z_i(\delta_i)&=Z_i^-+m_i\delta_i^\top,\\
\|m_i\delta_i^\top\|_F
&\leq\epsilon\|Z_{i,\mathrm{valid}}^-\|_F,
\end{aligned}
\end{equation}
where $\delta_i\in\mathbb R^d$ is shared across valid tokens and padding remains unchanged. We backpropagate the trajectory loss through the frozen action head to this offset only. For the v2 configuration, the loss combines Smooth L1 position error, with longitudinal and lateral coordinates normalized by 40\,m and 10\,m, and a heading term $0.1[1-\cos(\hat\theta-\theta^{\mathrm{GT}})]$, averaged over the future waypoints. The observation, planning inputs, and complete action-noise stream remain fixed during each search.

\paragraph{From GT guidance to validated repair pairs.}
We search the 3,926 v2 training scenes whose original score under the designated noise stream is below 70. Several relative offset budgets are explored independently, retaining intermediate candidates. The driving evaluator selects the candidate with the largest marginal gain, and a pair is accepted when its repaired score exceeds 90 and its marginal gain is positive. On v2, the gain accounts for both the current scene and its contribution to the next adjacent plan's consistency, as formalized in Eq.~\ref{eq:supp_marginal_gain}. This procedure yields 2,386 accepted pairs; the corresponding v1 construction yields 1,807 pairs.

GT thus supplies a differentiable direction for finding a repair, while simulated driving quality identifies the successful endpoint. Each accepted pair compares two conditions for the same scene and the same frozen generator. The selected offset is subsequently replayed unchanged under five action-noise streams. All pairs used to fit the bank come from the original training set.

\subsection{Repair Operator Bank}
\label{sec:appendix_bank}

\paragraph{Direction groups and a shared subspace.}
Define masked pooling by $\operatorname{pool}_m(Z)=Z^\top m/(\mathbf1^\top m)$. The effective difference associated with a repair pair is
\begin{equation}
d_i=\operatorname{pool}_{m_i}(Z_i^+-Z_i^-).
\end{equation}
We apply spherical $K$-means to the normalized $d_i$ in the original feature space. Independently, an uncentered SVD of differences normalized by their recorded repair RMS supplies the top-$r$ orthonormal directions $U\in\mathbb R^{d\times r}$. The RMS follows the configuration-specific definition below. Clustering groups similar repair directions, while the shared basis provides coordinates for fitting their offsets. Both use the accepted training pairs, and projection preserves the original cluster assignments.

\paragraph{Translation operators and their scale.}
Writing $\operatorname{unit}(v)=v/\|v\|_2$, the translation prototype of cluster $\mathcal C_k$ is
\begin{equation}
\label{eq:supp_centroid}
c_k=\operatorname{unit}\!\left(
\frac{1}{|\mathcal C_k|}\sum_{i\in\mathcal C_k}
\operatorname{unit}(U^\top d_i)\right).
\end{equation}
For implementation, we factor the overall translation scale in Eq.~\ref{eq:r3_fixed_operator} into a calibrated bank amplitude and a relative multiplier (denoted $\lambda$ below):
\begin{equation}
\label{eq:supp_bank_scale}
\delta_k=\lambda s_{\mathrm{bank}}Uc_k,
\qquad s_{\mathrm{bank}}=2D_0\sqrt d.
\end{equation}
Here $D_0$ is the median training repair RMS and $\lambda$ controls relative strength. The v2 bank computes $D_0$ from the pooled differences $d_i$; the v1 bank uses its recorded full-token repair RMS. Thus, $\lambda=1$ denotes the calibrated default amplitude. The relative search budget $\epsilon$ and the fitted bank scale serve different stages of construction.

\paragraph{Conditional operators.}
For an input-conditioned operator, let $x(Z)=U^\top\operatorname{pool}_m(Z)$. A small MLP predicts a subspace offset $q_k(Z)=D_0f_k(\widetilde{x}(Z))$, where $\widetilde{x}$ uses the cluster's fitted input normalization. Each pair supplies two equally weighted training roles: the original input $x_i^-$ targets $(x_i^+-x_i^-)/D_0$, and the repaired input $x_i^+$ targets zero. This learns the paired correction while encouraging an already repaired condition to remain unchanged. MSE fits the operator.

Both operator forms use the same native amplitude control. With $v_k=2Uq_k$, the final offset is
\begin{equation}
\delta_k(Z)=\lambda v_k(Z)
\min\!\left(1,\frac{2D_0}{\operatorname{RMS}(v_k(Z))}\right),
\end{equation}
with zero output when $v_k=0$. For a translation, $q_k=D_0\sqrt d\,c_k$, giving Eq.~\ref{eq:supp_bank_scale}. The v2 bank contains 32 translations. The v1 bank contains 20 translations and 12 MLPs, with the form selected separately for each cluster using five held-out training-session folds and then fitted on all accepted pairs.

\paragraph{Candidate construction.}
The bank is fixed before preview and router training. Each $T_k$ acts independently on the original $Z$, and identity $T_0(Z)=Z$ supplies an explicit unchanged candidate. The resulting $K+1$ candidates represent alternative conditions for the same planner. Online selection is performed by RPR, using the predicted behavior of each candidate and current-scene evidence.

\subsection{Three-Step Trajectory Preview}
\label{sec:appendix_preview}

\paragraph{Distilling the frozen generator's response.}
Preview DiT is initialized from an independent copy of the corresponding action head. It reduces denoising calls while retaining the copied denoiser architecture; the original head used for final generation remains fixed. For ReCogDrive, three denoising calls cover the original five-step schedule in groups of two, two, and one. A zero-initialized noise adapter encodes the grouped noise increments. The copied feature encoder and noise-scale parameters remain fixed, while the preview denoiser and adapter are trained.

For candidate $Z_{ik}=T_k(Z_i)$, the teacher supplies its final normalized denoised state $x_{ik}^{G}$ under the same scene inputs and action-noise stream. The preview predicts $\hat x_{ik}$ and minimizes
\begin{equation}
\label{eq:r3_predictor_loss}
\mathcal L_{\mathrm{pred}}
=16\,\mathbb E_{i,k}
\operatorname{MSE}(\hat x_{ik},x_{ik}^{G}),
\end{equation}
where MSE averages the $8\times3$ waypoint entries. Supervision captures how the original generator responds to a repaired condition, aligning the preview with the behavior that the final planner will execute.

\paragraph{Trajectory queries.}
After four training epochs, Preview DiT is frozen. The pretrained, frozen Trajectory Encoder from DrivoR maps each flattened $8\times3$ trajectory through a $24\!\to\!1024\!\to\!256$ MLP with ReLU, producing one query per candidate. These queries expose the behavioral consequences of alternative repairs to the router. The final trajectory is always generated afresh by the original action head under the selected representation, using its complete five-step schedule.

\subsection{Repair-Preview Routing}
\label{sec:appendix_router}

\paragraph{Scene-conditioned candidate evaluation.}
The router initializes its Transformer decoder and six component heads from DrivoR. Candidate queries interact through self-attention and attend to 16 front-camera scene tokens of width 256, obtained by applying the frozen DINOv2 branch to the same current front-camera observation used by the planner. A frozen ego-state embedding supplies vehicle status. Only the router Transformer and component heads are updated in this stage; the bank, Preview DiT, Trajectory Encoder, scene encoder, and original VLA remain fixed.

\paragraph{Meta-score.}
For candidate $k$, the six sigmoid predictions are NC, DAC, TTC, EP, DDC, and C. Comfort uses the v1 comfort target or v2 history comfort, respectively. We aggregate the predictions as
\begin{equation}
\label{eq:r3_utility}
u_k=\sum_{c\in\mathcal M}\alpha_c\log p_k^c
+\log\!\frac{\sum_{c\in\mathcal W}\beta_c p_k^c}
{\sum_{c\in\mathcal W}\beta_c},
\end{equation}
where $\mathcal M=\{\mathrm{NC,DAC,DDC}\}$ and $\mathcal W=\{\mathrm{TTC,EP,C}\}$. The fixed coefficients appear in Table~\ref{tab:supp_utility_config}. This log utility combines constraint satisfaction and trajectory quality in a differentiable ranking score.

\paragraph{Labels from full trajectories.}
Let $\tau_{ik}^{G,s}$ be the original generator's full trajectory for candidate $k$ and matched noise stream $s$. With $S=5$, we use
\begin{equation}
\label{eq:supp_router_targets}
\begin{aligned}
y_{ik}^{c}&=\frac1S\sum_{s=1}^{S}
\operatorname{Score}_c(\tau_{ik}^{G,s}),\\
g_{ik}&=\frac1S\sum_{s=1}^{S}\Delta_{ik}^{s}.
\end{aligned}
\end{equation}
Component scores and the scores used to compute gains are normalized to the 0--1 scale. Gains may be positive or negative, with $g_{i0}=0$. On v1, $\Delta_{ik}^{s}$ is the PDMS difference from identity. On v2, let $q_i^s(k,h)$ denote the complete ePDMS at scene $i$ when its candidate is $k$ and the preceding adjacent scene uses $h$. For the next adjacent scene $n$, the single-replacement gain is
\begin{equation}
\label{eq:supp_marginal_gain}
\begin{aligned}
\Delta_{ik}^{s}
={}&q_i^s(k,0)-q_i^s(0,0)\\
&+q_n^s(0,k)-q_n^s(0,0).
\end{aligned}
\end{equation}
The next-scene contribution is zero when no adjacent successor exists. This label captures the repair's local driving gain and its effect on adjacent-plan consistency, with other decisions held at identity.

\paragraph{Gain-weighted learning.}
Equation~\ref{eq:r3_router_loss} combines component BCE, averaged over candidates and components, with pairwise ranking. Each unequal-gain pair contributes once, with the fixed training-set normalization
\begin{equation}
\label{eq:r3_rank_weights}
\begin{aligned}
w_{ijk}&=\frac{|g_{ij}-g_{ik}|}{C_{\mathrm{train}}},\\
C_{\mathrm{train}}&=\max\!\left(10^{-5},
\mathbb E_{i\in\mathcal D_{\mathrm{train}}}
\sum_{j<k}|g_{ij}-g_{ik}|\right).
\end{aligned}
\end{equation}
Noise averaging precedes the gain differences and weights, and tied candidates receive zero ranking weight. Both loss terms have unit coefficients. Component supervision learns individual driving criteria, while ranking emphasizes candidate differences with larger measured consequences.

\paragraph{Deployment.}
At each planning observation, the router selects from all $K+1$ candidates using a designated preview noise stream. In NAVSIM evaluation, this decision is reused across the five action-noise streams. The frozen original head generates each final trajectory, and the benchmark recomputes the complete selected policy's score, including v2 adjacent-plan consistency. Online routing requires only current observations, ego information, and candidate previews.

\subsection{Distinction from Prior Representation Interventions}
\label{sec:appendix_intervention}

R$^2$-VLA formulates representation repair as the discovery and reuse of validated corrections for a frozen driving planner. Its distinctive contribution lies in how the repair objective, supervision, and online decision are connected: successful corrections are discovered for individual failures, consolidated across scenes, and selected according to their predicted planning consequences. Table~\ref{tab:supp_intervention} summarizes these differences.

\paragraph{Optimization target.}
Semantic steering and feature control specify the behavior to induce. H\"aon et al.~\cite{haon2025mechanistic} modulate semantically aligned FFN neurons to control motion attributes; feature observers and controllers~\cite{buurmeijer2026observing} steer observer predictions into prescribed state or action intervals. In driving, LCS~\cite{hu2026lcs} strengthens navigation-command adherence through command-specific latent shifts. These targets provide explicit behavioral control, but a prescribed attribute or command alone does not determine which intervention improves the complete plan in a particular traffic scene. R$^2$-VLA targets the quality of the complete generated plan in a failure scene, using driving scores to identify beneficial corrections. COAST~\cite{miao2026coast} and LAE~\cite{das2025lae} also improve failed or unsafe behavior; the distinction is how successful corrections are constructed and how their suitability is determined online.

\paragraph{Supervision for constructing a repair.}
COAST derives a multiplicative gate from success and failure rollout subspaces. Its intervention fitting identifies outcome-associated activation geometry. LAE uses collision labels and latent histories to predict pre-collision activations, amplifying perceived risk to encourage earlier avoidance. Their construction objectives recover outcome-relevant structure or anticipate risk; neither specifies a GT-optimized, score-verified replacement condition for the same failed planning instance. LCS obtains shifts from command and global centroids, while L2S~\cite{parekh2025l2s} learns vectors derived from input-specific contrastive prompts.

R$^2$-VLA establishes each repair target through the frozen planner itself. GT trajectories guide an offline search over its conditioning representation, and driving scores select improved endpoints. The observation, generator, and action-noise stream are matched within each pair. Consequently, the paired difference records a concrete change in conditioning that has improved the same planner on that failure, giving repair supervision a direct within-scene behavioral interpretation. CRC then consolidates recurring corrections into shared operators, giving the bank a direct connection to verified planning improvements.

\paragraph{Online decision mechanism.}
Input dependence is already central to several interventions: L2S predicts a contextual shift, feature control reacts to the current observer output, and LAE selectively invokes its editor when a latent is classified as unsafe. COAST applies a task-level or denoising-step gate, while LCS indexes its shift by navigation command. These mechanisms determine the intervention directly from their respective control signals.

RPR makes the induced planning behavior part of the selection decision. It previews alternative shared repairs, combines their trajectories with current-scene evidence, and ranks them using supervision from driving-score components and measured gains. This makes selection sensitive to the consequences of competing interventions even when their scenes share a navigation command or a broad behavioral category, with identity available when the original condition is preferred. Few-step previews support this comparison across the bank; the selected condition alone receives a final full rollout from the original generator.

R$^2$-VLA thus contributes a connected mechanism for discovering, transferring, and selecting successful planning repairs, with driving quality supervising both repair construction and routing. This connection converts verified corrections from training failures into scene-specific decisions at deployment while preserving the original VLA and its action-generation capability.

\begin{table*}[t]
\centering
\small
\setlength{\tabcolsep}{4pt}
\renewcommand{\arraystretch}{1.15}
\begin{tabular}{p{0.17\textwidth}p{0.25\textwidth}p{0.25\textwidth}p{0.25\textwidth}}
\toprule
Approach & Intervention supervision & Online decision & Target of intervention \\
\midrule
Semantic / feature control~\cite{haon2025mechanistic,buurmeijer2026observing}
& Semantic neuron groups / labeled feature observers
& Chosen concept strength / minimal observer correction
& Motion attributes / prescribed feature intervals \\
L2S~\cite{parekh2025l2s}
& Input-specific contrastive prompt differences
& Predict a contextual shift directly
& MLLM safety and hallucination mitigation \\
LAE~\cite{das2025lae}
& Collision labels and pre-collision latent histories
& Detect unsafe states and predict a surrogate latent
& Earlier avoidance with preserved goal completion \\
COAST~\cite{miao2026coast}
& Success/failure rollout covariance subspaces
& Apply a task-level or denoising-step gate
& Improve robotic task success \\
LCS~\cite{hu2026lcs}
& Command-specific and global latent centroids
& Index a shift by navigation command
& Strengthen command adherence in driving \\
\midrule
R$^2$-VLA
& GT-guided, score-verified repairs of the same scene
& Rank shared repairs using scene evidence and trajectory previews
& Recover driving failures through improved full-plan quality \\
\bottomrule
\end{tabular}
\caption{Design distinctions among representation interventions. R$^2$-VLA links successful same-scene repair endpoints to a shared operator bank and selects operators through their predicted planning consequences. The comparison describes the methods' intervention objectives and decision mechanisms.}
\label{tab:supp_intervention}
\end{table*}

\FloatBarrier
\section{Additional Experiments and Analysis}
\label{sec:appendix_additional_experiments}

The following experiments examine how CRC supplies useful repair candidates, how RPR converts them into planning gains, and how the resulting system transfers across evaluations. We also report training and deployment costs and illustrate routed repairs in real driving scenes. Unless stated otherwise, experiments use the ReCogDrive-IL/v2 configuration with $K=32$, $r=48$, and $\lambda=1$.

\subsection{Evaluation and Ablation Protocols}
\label{sec:appendix_ablation}

\paragraph{Matched evaluation.}
The NAVSIM v1 results use the v1.1 PDMS implementation; v2 uses the v2.2 single-stage ePDMS implementation. Both main configurations evaluate 12,146 \texttt{navtest} scenes over a 4\,s horizon with log-replayed background traffic. Each score averages five matched action-noise streams and uses the 0--100 scale. The complete selected policy is scored after routing, including adjacent-plan consistency on v2. Score-band membership uses each scene's five-stream Base mean, with 70 and 90 included in the middle band.

\paragraph{Common ablation settings.}
Table~\ref{tab:exp_ablation} uses the same frozen planner and 33 candidates. Whenever a control changes the bank, its full-trajectory feedback is regenerated and its preview and router are retrained with the same scene sets and four-epoch budgets. Controls changing only the preview retrain the affected preview and router. A1--A2 and B1--B3 average three randomized constructions or selections, each evaluated over five action-noise streams. Failure Gain always uses the same 1,251 Base$<70$ scenes. Training settings and repeat protocols are listed in Appendix~\ref{sec:appendix_sensitivity}.

\paragraph{Replacing complete modules.}
A1 constructs 32 Gaussian random directions in the original 384-dimensional space. Their RMS values are sampled log-uniformly from $10^{-4}s_B$ to $s_B$, where $s_B$ is the representation RMS estimated from 1,024 training scenes. It replaces the complete CRC bank, including its learned direction and scale construction, while retaining RPR. A2 retains CRC but selects uniformly from its 32 repairs and identity. A3 retains CRC and fully decodes all 33 candidates, then uses the official NAVSIM-v2 DrivoR checkpoint with four current cameras to select among the complete trajectories. Its scorer remains fixed, and the selected operator is reused across the five evaluation streams.

\paragraph{Isolating CRC components.}
B1 retains the 2,386 source scenes but replaces their repair differences with independent Gaussian directions and random lengths, using a common rescaling to match the median repair RMS. It then refits the clusters, shared basis, and translations. B2 retains the validated differences and learned basis but assigns each pair independently and uniformly to one of 32 groups before refitting the translations. B3 retains the original differences and cluster memberships but replaces the learned basis with a random orthonormal 48-dimensional basis, obtained by QR factorization of a Gaussian matrix. B2 and B3 use the main bank's physical offset RMS. These controls assess the roles of validated pair information, direction grouping, and the learned subspace.

\paragraph{Isolating RPR components.}
C1 replaces Preview DiT with a direct trajectory readout using two attention blocks of width 256 and eight learned waypoint queries. It is trained on the same final-state targets, followed by router retraining. The readout is randomly initialized and uses learning rate $10^{-4}$; Preview DiT inherits the original head and uses $10^{-5}$. C2 retains the learned previews, front-camera scene features, and utility coefficients, while leaving the router Transformer and six heads at their NAVSIM-v1 DrivoR initialization. Thus, A3 evaluates a fixed v2 scorer on complete trajectories with four cameras, whereas C2 evaluates the unadapted initialization of the front-camera preview router.

\subsection{Value of Representation-Repair Candidates}
\label{sec:supp_candidate_comparison}

\begin{table}[!htbp]
\centering
\caption{\textbf{Repaired candidates versus native action sampling.} Entries are ePDMS ($\uparrow$). Both pools contain 33 complete trajectories from the same frozen generator. Learned routers use matched training protocols with feedback from their respective pools and make a new choice for each action-noise stream. The joint oracle uses true outcomes and adjacent-plan consistency within the evaluated finite pool.}
\label{tab:supp_candidates}
\small
\setlength{\tabcolsep}{4pt}
\renewcommand{\arraystretch}{1.13}
\begin{tabularx}{\linewidth}{@{}>{\raggedright\arraybackslash}Xrr@{}}
\toprule
Candidate pool & Learned routing & Joint oracle \\
\midrule
Native action-noise samples & 88.82 & 90.39 \\
\rowcolor{crrrow}
CRC representation repairs & \textbf{91.07} & \textbf{95.05} \\
\bottomrule
\end{tabularx}
\end{table}

The native-sampling baseline generates 33 complete trajectories from the unchanged representation. Candidate 0 uses the corresponding Base noise stream, and the remaining candidates use distinct deterministically seeded streams. We train its router on the pool's own score components and gains, using the same router architecture, scene inputs, and training exposure as the CRC control. Both systems select independently for each evaluation stream and use complete five-step trajectories as routing inputs.

Under this matched protocol, CRC candidates achieve 91.07 ePDMS versus 88.82 for native sampling: a 2.25-point advantage with a paired session-bootstrap 95\% interval of $[1.59,2.88]$. Their joint finite-pool oracles reach 95.05 and 90.39, respectively (Table~\ref{tab:supp_candidates}). These results show that repairing the generator's condition supplies useful planning alternatives beyond those obtained by sampling additional action noise.

\subsection{Routing Recovery and Preservation}
\label{sec:supp_routing_analysis}

\begin{figure*}[!t]
\centering
\includegraphics[width=\textwidth]{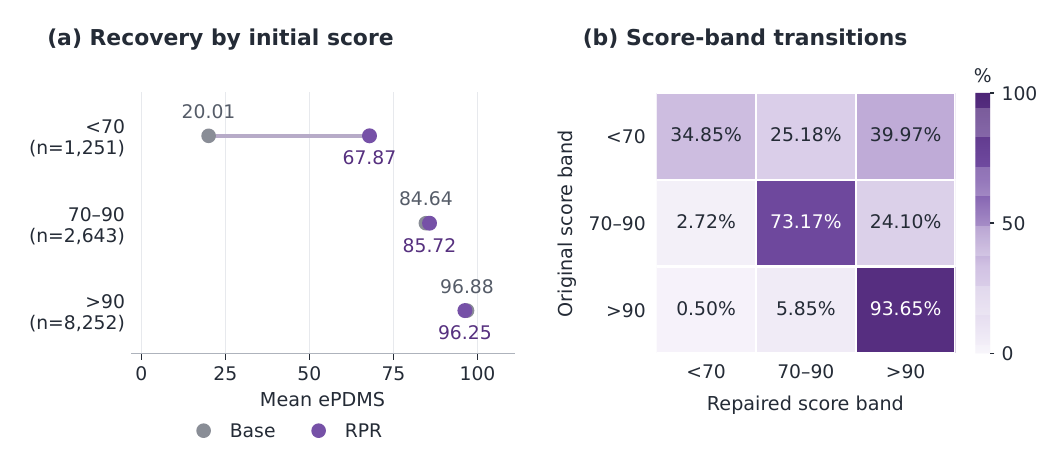}
\caption{\textbf{Recovery across the complete test distribution.} Left: Base and RPR mean scores within the same initial-score groups. Right: row-normalized transitions from the Base group to the repaired score group. Every scene score averages five matched action-noise streams, and the boundary values 70 and 90 belong to the middle band. Failure recovery drives the overall improvement, while 93.65\% of initially high-scoring scenes retain scores above 90.}
\label{fig:supp_recovery}
\end{figure*}

\begin{table}[!htbp]
\centering
\caption{\textbf{Contribution of router adaptation by Base score.} Entries are mean ePDMS changes relative to Base within the same scene groups. C2 and RPR share the bank, previews, front-camera features, and utility coefficients.}
\label{tab:supp_router_bands}
\small
\setlength{\tabcolsep}{4pt}
\renewcommand{\arraystretch}{1.1}
\begin{tabularx}{\linewidth}{@{}>{\raggedright\arraybackslash}Xrrr@{}}
\toprule
Base score & Scenes & C2 gain & RPR gain \\
\midrule
$<70$ & 1,251 & +46.49 & \textbf{+47.87} \\
$70$--$90$ & 2,643 & $-2.67$ & \textbf{+1.08} \\
$>90$ & 8,252 & $-2.52$ & \textbf{$-0.63$} \\
\midrule
Overall & 12,146 & +2.50 & \textbf{+4.74} \\
\bottomrule
\end{tabularx}
\end{table}

\paragraph{Learning when to apply a repair.}
Table~\ref{tab:supp_router_bands} complements the main ablation by separating failure recovery from changes to stronger Base plans. Router adaptation increases the failure gain from 46.49 to 47.87, turns the middle-band change from $-2.67$ to $+1.08$, and improves the high-band change from $-2.52$ to $-0.63$. The overall gain rises from 2.50 to 4.74. RPR therefore learns to use the same repair opportunities more selectively across the full scene distribution.

The score transitions in Table~\ref{tab:exp_recovery} further connect these gains to concrete recovery. Of the original failure group, 65.15\% move out of the below-70 band and 39.97\% exceed 90. In the middle group, 24.10\% move above 90. Among initially high-scoring scenes, 93.65\% remain above 90 and 3,513 of 8,252 improve further. Across the test set, the below-70 share falls from 10.30\% to 4.52\%.

\paragraph{Current-scene evidence complements trajectory previews.}
With the bank and previews fixed, we also retrain the router under alternative scene inputs. Removing the additional DINO scene tokens yields 87.86 ePDMS. Reusing frozen visual features from the original driving VLM through a trained adapter yields 88.59, while the full DINO scene branch reaches 91.04. Each variant retains ego information and the same router training budget. This comparison supports combining candidate behavior with an explicit current-scene representation when choosing the repair.

\subsection{Shared Operator Effects and Case Analysis}
\label{sec:appendix_case_detail}

\begin{table*}[!t]
\centering
\caption{\textbf{Details of the six selected repair examples in Fig.~\ref{fig:operator_repair_cases}.} Scores and ADE refer to the displayed action-noise sample. The last column evaluates the same RPR-selected operator over five streams. The examples illustrate distinct corrections in six different test driving logs; together they comprise 30 repaired rollouts.}
\label{tab:supp_cases}
\small
\setlength{\tabcolsep}{5pt}
\renewcommand{\arraystretch}{1.15}
\begin{tabularx}{\textwidth}{@{}cc>{\raggedright\arraybackslash}Xcccc@{}}
\toprule
Case & Operator & Correction & Base $\to$ repair & GT & ADE (m), Base $\to$ repair & Five-stream range \\
\midrule
A & O10 & Left-turn road compliance & $0\to100.00$ & 100.00 & $0.503\to0.223$ & 100.00--100.00 \\
B & O32 & Launch progress and alignment & $0\to99.96$ & 100.00 & $0.872\to0.486$ & 98.56--99.96 \\
C & O31 & Right-turn road compliance & $0\to100.00$ & 100.00 & $0.498\to0.194$ & 100.00--100.00 \\
D & O30 & Slowing for a lead vehicle & $0\to100.00$ & 91.02 & $0.871\to0.496$ & 94.58--100.00 \\
E & O03 & Waiting for a crossing bus & $0\to100.00$ & 100.00 & $1.786\to0.252$ & 100.00--100.00 \\
F & O28 & Lateral collision avoidance & $0\to100.00$ & 100.00 & $0.752\to0.289$ & 100.00--100.00 \\
\bottomrule
\end{tabularx}
\end{table*}

\paragraph{Measuring recurring behavioral effects.}
For Fig.~\ref{fig:operator_repair_cases}, we describe each operator's trajectory change relative to Base under the same scene and action noise using six physical quantities: forward and lateral displacement at 4\,s, heading at 4\,s, mean segment speed, forward displacement in the first second, and the forward-displacement increment over the last two seconds. Common feature scales are estimated on the training set, and centering and PCA are fitted to the 32 training-set operator means. The resulting transform is fixed for the test set. The first two axes retain 94.77\% of the variance among these mean effects.

The figure estimates mean effects over 130 training sessions and 44 test sessions using 5,000 whole-session paired bootstrap resamples per split. Each resample uses the same sampled sessions for all operators, and the ellipses show 95\% covariance contours. The shared coordinate system makes recurring operator tendencies comparable across the two splits. The accompanying repairs show how these tendencies are expressed in individual scenes.

Across the five action-noise streams, each shared operator exhibits closely aligned population-mean effects within each split in the fixed training coordinates. Across training and test splits, 31 of the 32 operators retain the sign of their mean forward-displacement effect, supporting recurring longitudinal tendencies.

\paragraph{Diverse repairs under the frozen generator.}
The selected examples in Table~\ref{tab:supp_cases} cover turning, launch, longitudinal interaction, and lateral avoidance. All displayed failures improve from zero to at least 99.96 ePDMS, and ADE to the recorded GT decreases in every case. Keeping each selected operator fixed over five noise streams yields 30 repaired rollouts, all scoring at least 94.58. ADE uses the eight output waypoints over the 4\,s planning horizon. These examples illustrate the correction behaviors underlying the population-level recovery statistics in Table~\ref{tab:exp_recovery}.

\paragraph{A shared offset yields scene-dependent behavior.}
Case D illustrates this property particularly clearly. O30 has an average test-set forward-displacement effect of only $-0.009$\,m, but reduces the 4\,s displacement by 0.867\,m in this following scene, restoring collision and time-to-collision scores from zero to one. Under the same preceding-plan context, the repair scores 100 versus 91.02 for GT. It makes 5.23\,m of progress along the scoring reference path, compared with 3.66\,m for GT, while maintaining the relevant safety and compliance scores. This example connects GT-guided discovery and driving-score validation: a reusable representation offset recovers compliant progress through the original frozen generator in the current scene.

\subsection{Generalization and Training Repeats}
\label{sec:supp_transfer}

\begin{figure*}[!t]
\centering
\includegraphics[width=\textwidth]{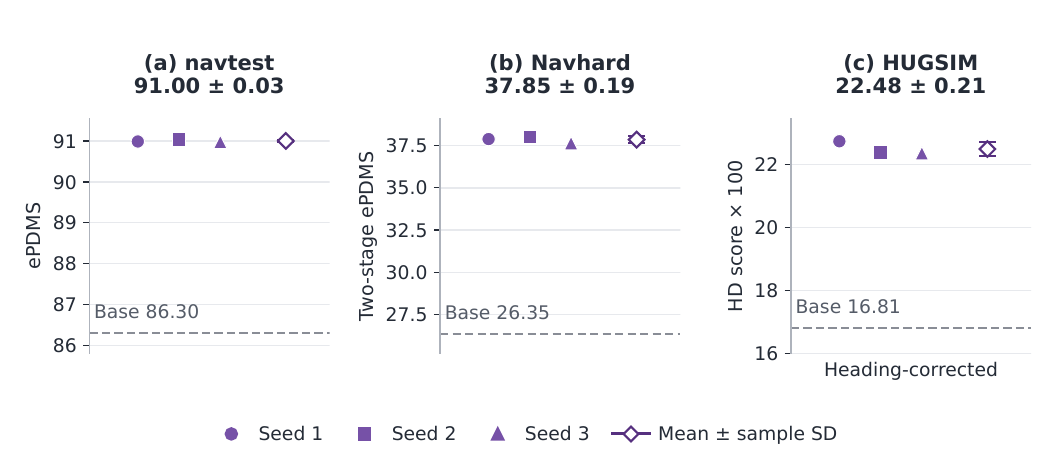}
\caption{\textbf{Training repeatability and frozen transfer.} The three points in each panel are independently trained auxiliary systems, each evaluated over five action-noise streams. Diamonds and error bars show the mean and sample standard deviation across these three training seeds. The same trained bank, preview, and router are reused on Navhard and HUGSIM. HUGSIM uses the matched heading-corrected controller. Every trained system improves on its corresponding frozen Base.}
\label{fig:supp_seed_transfer}
\end{figure*}

\begin{table*}[!t]
\centering
\caption{\textbf{Repeated training and frozen transfer of the IL/v2 system.} Each trained system is evaluated on \texttt{navtest}, then reused on Navhard and HUGSIM without retraining. All entries average five action-noise streams. HUGSIM reports HD-score $\times100$ under the matched heading-corrected controller. The last row reports the mean and sample standard deviation across three training seeds, separately from the main single-model result.}
\label{tab:supp_transfer_repeats}
\small
\setlength{\tabcolsep}{12pt}
\renewcommand{\arraystretch}{1.13}
\begin{tabularx}{\textwidth}{@{}>{\raggedright\arraybackslash}Xccc@{}}
\toprule
System / training seed & \texttt{navtest} ePDMS & Navhard ePDMS & HUGSIM HD \\
\midrule
Frozen Base & 86.30 & 26.35 & 16.81 \\
R$^2$-VLA / Seed 1 & 90.99 & 37.89 & 22.73 \\
\rowcolor{crrrow}
R$^2$-VLA / Seed 2 (main) & 91.04 & 38.02 & 22.37 \\
R$^2$-VLA / Seed 3 & 90.98 & 37.65 & 22.35 \\
\midrule
Three-seed mean $\pm$ s.d. & $91.00\pm0.03$ & $37.85\pm0.19$ & $22.48\pm0.21$ \\
\bottomrule
\end{tabularx}
\end{table*}

\paragraph{Transfer with the learned system fixed.}
Navhard uses reactive two-stage evaluation over 5,912 observations in 225 mapping groups. HUGSIM evaluates 436 scenarios in 81 reconstruction groups. We reuse the IL/v2 bank, preview, and router from the existing learned weights without retraining on either transfer benchmark. Base and R$^2$-VLA use the same controller within each HUGSIM comparison.

The heading-corrected controller fixes the heading-axis order when converting trajectories to controls; simulator dynamics and HD-score computation are unchanged. In closed-loop evaluation, RPR selects a repair anew at every replanning step from the current observation.

Table~\ref{tab:supp_transfer_repeats} shows that the main system improves Navhard from 26.35 to 38.02 and HUGSIM from 16.81 to 22.37. The paired gains are 11.68 points on Navhard, with a 95\% interval of $[8.71,14.55]$, and 5.56 on HUGSIM, with an interval of $[4.20,6.96]$. Resampling preserves the corresponding mapping or reconstruction groups. The original upstream HUGSIM controller also shows improvement, from 9.17 to 16.51, supporting the benefit under both controller implementations.

\paragraph{Consistency across training seeds.}
The three auxiliary-training runs achieve 90.98--91.04 on \texttt{navtest} and improve both transfer evaluations. Their mean is $91.00\pm0.03$ ePDMS, with similarly consistent transfer results. The mean and sample standard deviation describe independent training repeats of the fixed recipe; each individual evaluation averages five action-noise streams.

\subsection{Training Cost and Action-Head Post-Training}
\label{sec:supp_post_training}

\begin{figure*}[!t]
\centering
\includegraphics[width=\textwidth]{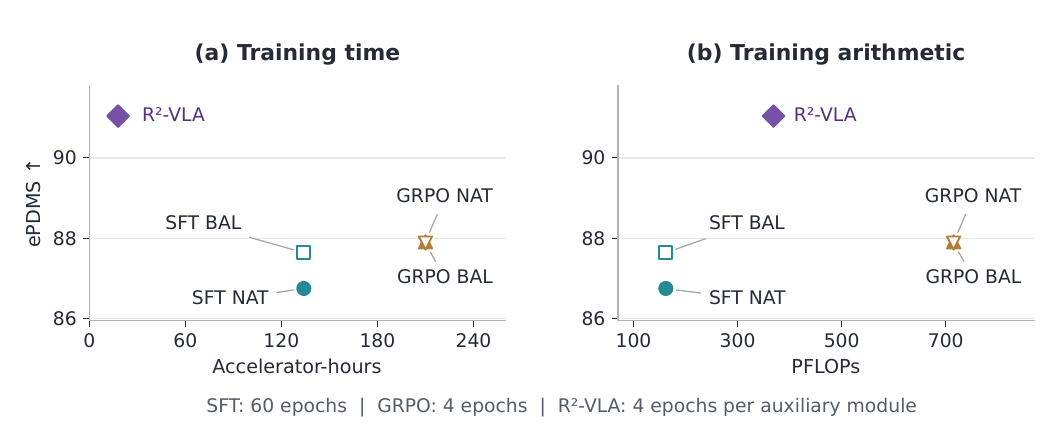}
\caption{\textbf{Training cost and planning quality.} SFT and GRPO use 60 and 4 post-training epochs, respectively. R$^2$-VLA trains its preview and router for 4 epochs each, reaching 91.04 ePDMS in 18 accelerator-hours. Multi-candidate preview training requires more computation than SFT, while GRPO incurs the greatest computation through repeated rollouts and scoring.}
\label{fig:supp_training_cost}
\end{figure*}

\begin{table}[!htbp]
\centering
\caption{\textbf{Training cost and planning quality.} All methods start from existing pretrained weights and use PPU-ZW810E accelerators. SFT uses 60 epochs of post-training and GRPO uses 4 epochs. R$^2$-VLA trains its preview and router for 4 epochs each. NAT and BAL denote natural and balanced scene sampling.}
\label{tab:supp_post_training}
\small
\setlength{\tabcolsep}{4pt}
\renewcommand{\arraystretch}{1.13}
\begin{tabularx}{\linewidth}{@{}>{\raggedright\arraybackslash}Xrrr@{}}
\toprule
Method & Accel.-h & PFLOPs & ePDMS$\uparrow$ \\
\midrule
SFT NAT & 134 & 162 & 86.75 \\
SFT BAL & 134 & 162 & 87.64 \\
GRPO NAT & 210 & 715 & 87.91 \\
GRPO BAL & 210 & 715 & 87.88 \\
\rowcolor{crrrow}
R$^2$-VLA & \textbf{18} & 369 & \textbf{91.04} \\
\bottomrule
\end{tabularx}
\end{table}

\paragraph{Post-training from existing weights.}
The SFT and GRPO baselines update all 33.74M parameters of the original action head, while keeping the visual and language backbones fixed. Both use the same pool of 85,813 driving training scenes and global batch size 64. Natural sampling follows the full training distribution; balanced sampling draws equally from failures with a Base score below 70 under stream $S_0$ and the disjoint nonfailure pool. SFT is trained for 60 epochs and GRPO for 4 epochs, with eight rollouts per scene. R$^2$-VLA keeps the original policy frozen and trains Preview DiT and the Repair Router from their existing initializations.

\paragraph{Computation and training efficiency.}
Training the preview over multiple repair candidates increases the computation of R$^2$-VLA above SFT. GRPO has the largest computational cost because each scene requires repeated policy rollouts and scoring. R$^2$-VLA batches candidate previews and trains a compact router, reaching 91.04 ePDMS after four epochs per auxiliary module and only 18 accelerator-hours (Table~\ref{tab:supp_post_training} and Fig.~\ref{fig:supp_training_cost}). This is 3.13 points above the strongest post-training baseline, with substantially less training time than SFT or GRPO. These results demonstrate fast convergence and effective planning improvement through auxiliary training while preserving the original driving policy.

\subsection{Deployment Cost}
\label{sec:appendix_cost}

\begin{table}[!ht]
\centering
\caption{\textbf{Inference cost on IL/v2.}
Engineering-optimized Base and R$^2$-VLA (opt.), including auxiliaries.
Latency is in ms.
FLOPs are estimated per request ($\mathrm{T}=10^{12}$; one MAC counts as two FLOPs).}
\label{tab:exp_efficiency}
\small
\setlength{\tabcolsep}{3pt}
\renewcommand{\arraystretch}{1.08}
\begin{tabularx}{\linewidth}{@{}>{\raggedright\arraybackslash}X>{\columncolor{crrscore}}cccc@{}}
\toprule
\multirow{2}{*}{Method} & \multirow{2}{*}{ePDMS$\uparrow$} &
\multicolumn{2}{c}{Latency$\downarrow$} & \multirow{2}{*}{TFLOPs$\downarrow$} \\
\cmidrule(lr){3-4}
& & P50 & P95 & \\
\midrule
Base (opt.) & 86.30 & \textbf{490.07} & \textbf{499.64} & \textbf{15.31} \\
\rowcolor{crrrow}
\textbf{R$^2$-VLA (opt.)} & \textbf{91.04} & 500.70 & 506.20 & 15.86 \\
\bottomrule
\end{tabularx}
\end{table}

\paragraph{Raw-image inference.}
Table~\ref{tab:exp_efficiency} uses 128 scenes, batch size one, 32 warm-up requests, and five timed repetitions per scene on a PPU-ZW810E. Timing begins with prefetched JPEG bytes and includes decoding, preprocessing, transfers, and model execution. With the same frozen IL weights and matched noise, median latency changes from 490.07 to 500.70\,ms (+2.2\%), alongside a 4.74-point ePDMS gain.

Both deployments cache conditioning computations and omit unused vocabulary-output computation. R$^2$-VLA additionally uses execution-graph replay and overlaps scene encoding; the measured Base does not use replay. All 33 candidates, three-step previews, routing, and full five-step final generation are retained. The optimized system reproduces all 12,146 selected operators and 60,730 final test trajectories bit for bit. Both measurements use the same hardware model and input protocol.

\begin{table}[!htbp]
\centering
\caption{\textbf{Inference component medians.} Intervals use the same 640 timed requests as the optimized R$^2$-VLA deployment. The scene branch overlaps other work, so these medians are reported separately from end-to-end latency.}
\label{tab:supp_component_cost}
\small
\setlength{\tabcolsep}{4pt}
\renewcommand{\arraystretch}{1.1}
\begin{tabularx}{\linewidth}{@{}>{\raggedright\arraybackslash}Xr@{}}
\toprule
Component & Median (ms) \\
\midrule
Image decoding and preprocessing & 95.20 \\
VLM and representation projection & 318.21 \\
33 previews and Trajectory Encoder & 62.94 \\
DINO scene branch and ego embedding & 28.59 \\
Repair Router and candidate selection & 0.51 \\
Selected repair and full action generation & 23.17 \\
Input / output transfer & 0.77 / 0.05 \\
\bottomrule
\end{tabularx}
\end{table}

\paragraph{Component accounting.}
Table~\ref{tab:supp_component_cost} includes the visual encoder and projection in the VLM interval, trajectory embeddings in the preview interval, and scoring plus selection in the router interval. Overlapping medians are not additive; end-to-end latency is timed directly.

\FloatBarrier

\subsection{Qualitative Analysis of Routed Repairs}
\label{sec:qualitative_routing}
\label{sec:supp_qualitative_routing}

\paragraph{Selecting a repair for the current scene.}
Figures~\ref{fig:supp_routed_bank_01}--\ref{fig:supp_routed_bank_08} show one held-out NAVSIM v2 scene for each of the 32 operators in the ReCogDrive-IL bank. In every example, RPR selects the displayed repair from all 33 candidates. The selected repair attains the highest scene ePDMS on both the displayed stream and the five-stream mean, with adjacent choices held at their deployed values; 14 of the 32 five-stream maxima are unique. These beneficial examples illustrate the range of corrections available to the learned router.

Each row pairs the front-camera observation with four full action-head plans under matched action noise. Forward points right and ego-left points up. End markers identify the selected repair (teal circle), Base (red square), and two lower-scoring alternatives (purple triangle and orange diamond). The right panel shows the signed change from Base in the indicated forward or left coordinate over time, making differences between overlapping paths visible. Panel labels report the predicted router rank among all 33 candidates and the measured ePDMS of the displayed rollout. Tie counts refer to the five-stream mean. RPR uses one choice per scene across the five streams. Together, these views connect the current traffic context, competing repair responses, and the final selected plan.

\paragraph{Reusing a shared operator across driving sessions.}
Figure~\ref{fig:supp_cross_scene} shows six operators, each selected in three scenes from different driving sessions. O13 shortens forward displacement, while O20 and O22 extend it. O15 and O10 shift the endpoint left, and O31 shifts it right. These directions recur across changes in road geometry and the original plan, while their magnitudes vary with the scene. The examples show how a shared representation offset produces a useful, scene-dependent planning response through the frozen generator.

\paragraph{Preserving an effective original plan.}
In Fig.~\ref{fig:supp_identity}, RPR ranks identity first in two scenes where Base already achieves 100 ePDMS. The displayed alternative repairs receive lower measured scores. The unchanged candidate therefore enables the router to preserve an effective plan as well as select a correction when beneficial, complementing the recovery and preservation analysis in Appendix~\ref{sec:supp_routing_analysis}.

\paragraph{Behavior at the first Base failure.}
Figure~\ref{fig:supp_critical_events} examines the six main-paper cases at the first road-compliance violation or collision of Base. Matched-time vehicle footprints reveal how the selected repairs alter the critical interaction: retaining the road through a bend, adjusting progress, slowing for a lead vehicle or crossing bus, and increasing lateral clearance. These views connect the score improvements to specific geometric and temporal changes in the executed plans.

\clearpage
\onecolumn
\noindent\begin{minipage}{\textwidth}\centering
\includegraphics[width=\linewidth]{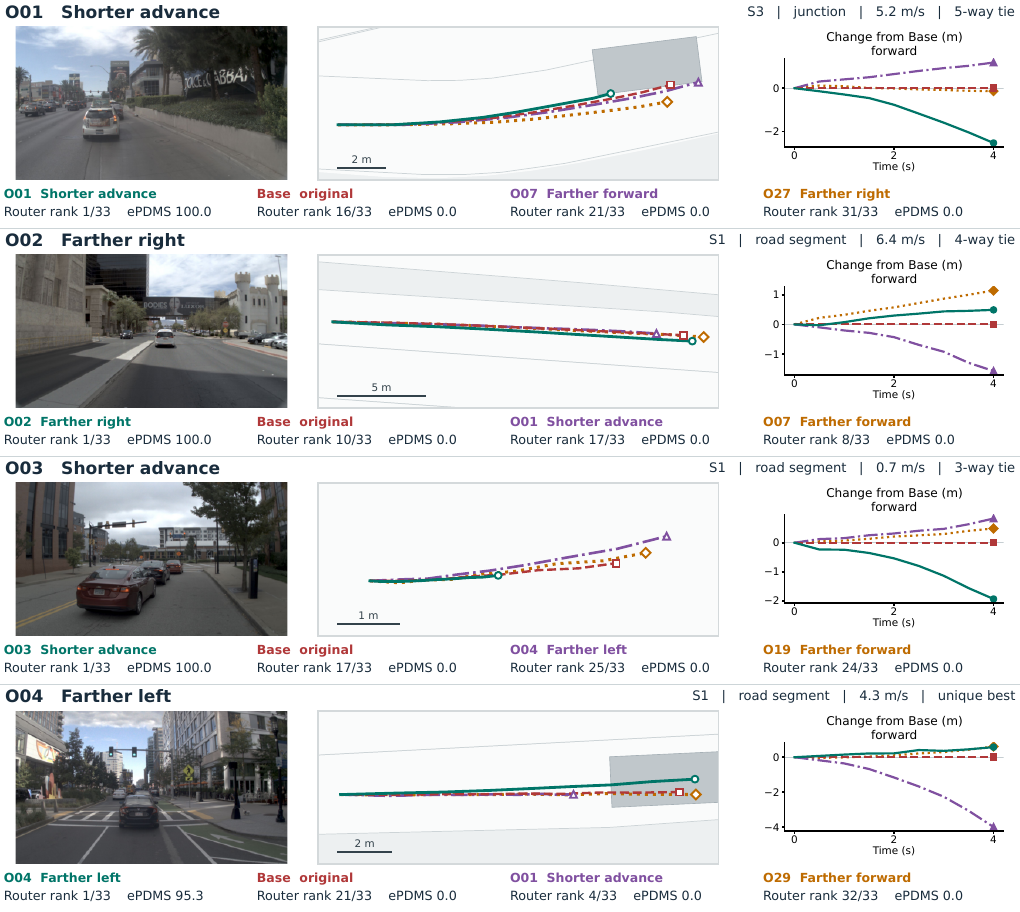}
\captionsetup{hypcap=false}\captionof{figure}{\textbf{Routed repairs, O01--O04.} In the O01 scene the selected plan ends 2.5 m behind Base at 4 s. Its displayed ePDMS increases from 0.0 to 100.0.}\label{fig:supp_routed_bank_01}
\end{minipage}\par
\clearpage

\noindent\begin{minipage}{\textwidth}\centering
\includegraphics[width=\linewidth]{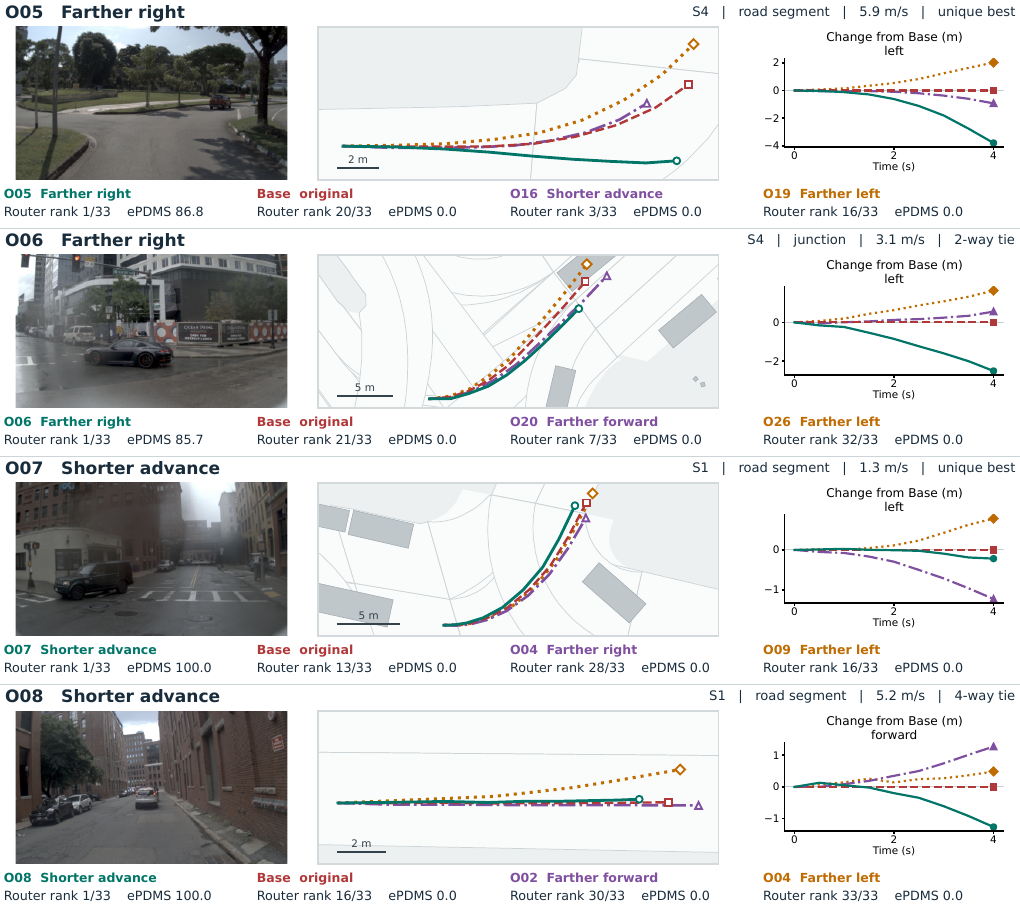}
\captionsetup{hypcap=false}\captionof{figure}{\textbf{Routed repairs, O05--O08.} In the O05 scene the selected plan ends 3.8 m to the right of Base at 4 s. Its displayed ePDMS increases from 0.0 to 86.8.}\label{fig:supp_routed_bank_02}
\end{minipage}\par
\clearpage

\noindent\begin{minipage}{\textwidth}\centering
\includegraphics[width=\linewidth]{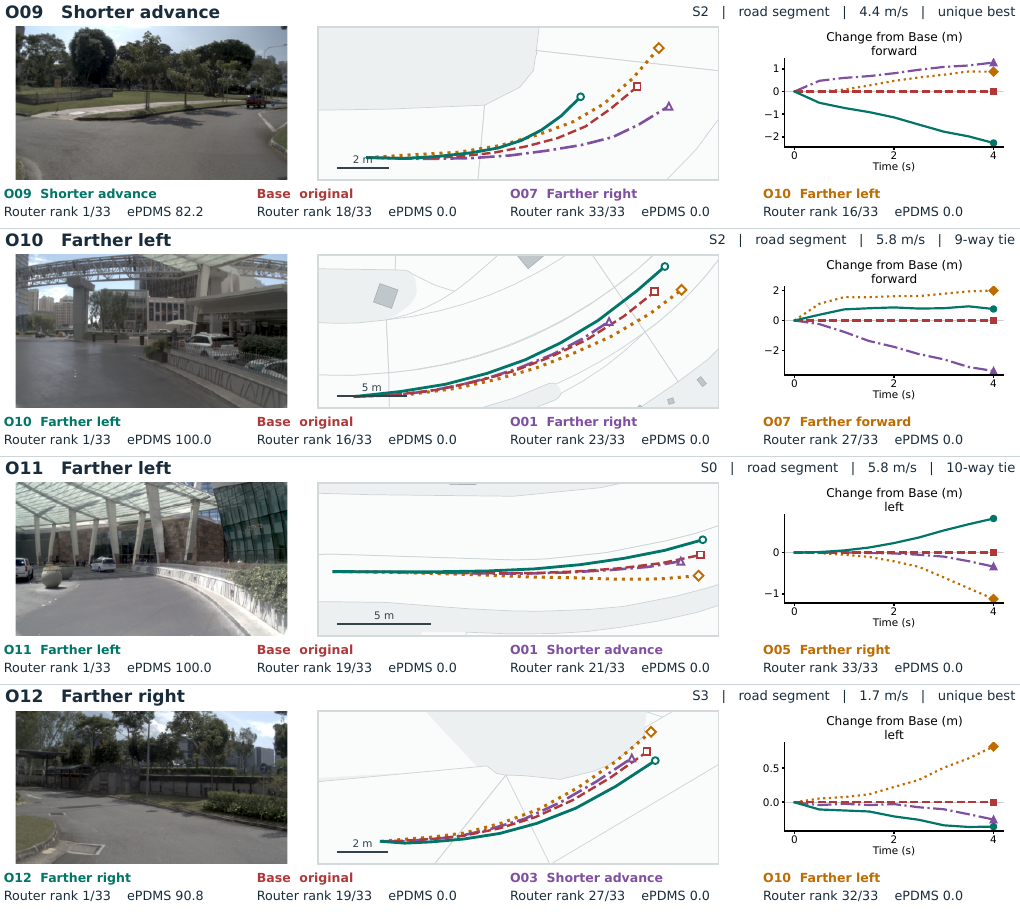}
\captionsetup{hypcap=false}\captionof{figure}{\textbf{Routed repairs, O09--O12.} In the O10 scene the selected plan ends 1.9 m to the left of Base at 4 s. Its displayed ePDMS increases from 0.0 to 100.0.}\label{fig:supp_routed_bank_03}
\end{minipage}\par
\clearpage

\noindent\begin{minipage}{\textwidth}\centering
\includegraphics[width=\linewidth]{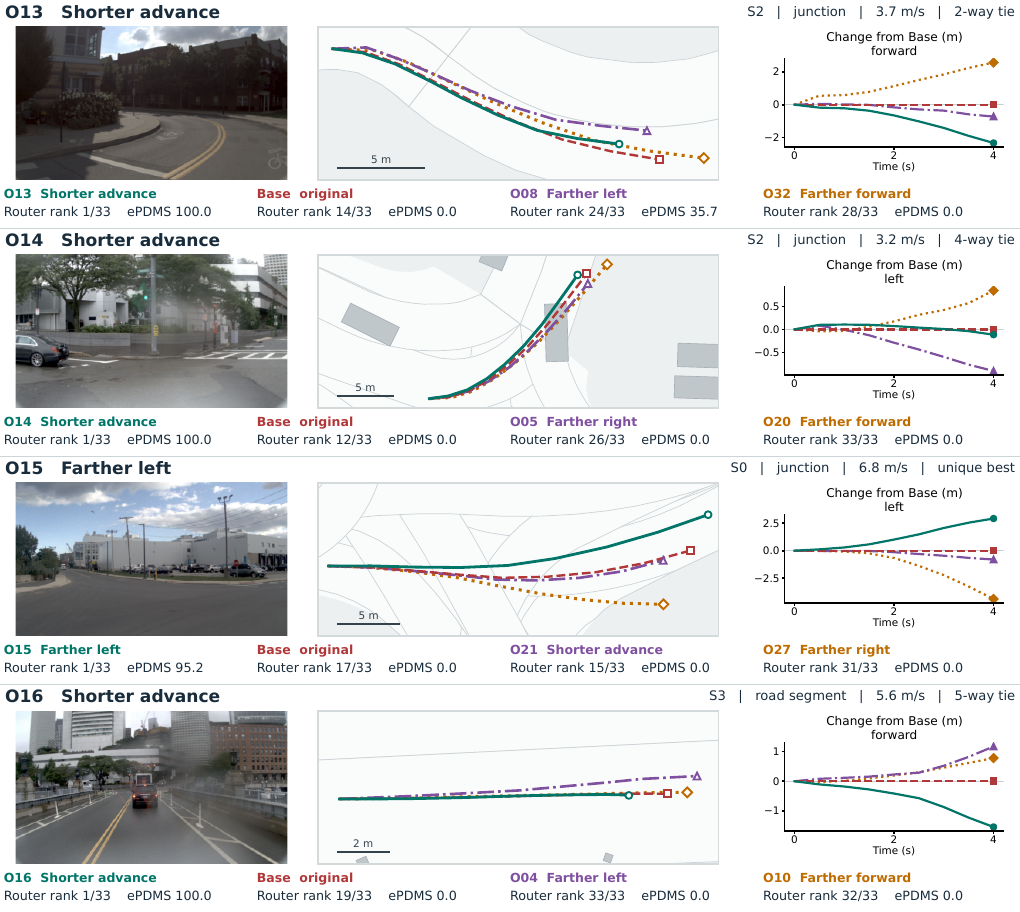}
\captionsetup{hypcap=false}\captionof{figure}{\textbf{Routed repairs, O13--O16.} In the O15 scene the selected plan ends 2.9 m to the left of Base at 4 s. Its displayed ePDMS increases from 0.0 to 95.2.}\label{fig:supp_routed_bank_04}
\end{minipage}\par
\clearpage

\noindent\begin{minipage}{\textwidth}\centering
\includegraphics[width=\linewidth]{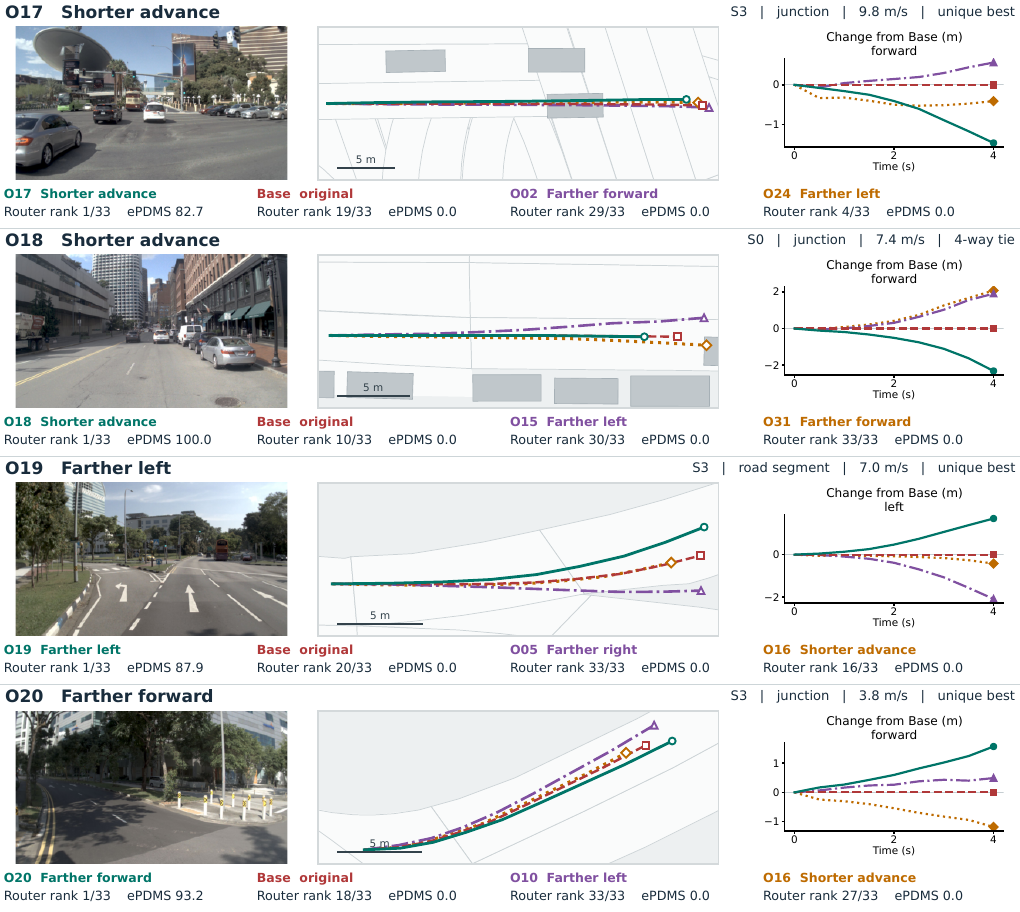}
\captionsetup{hypcap=false}\captionof{figure}{\textbf{Routed repairs, O17--O20.} In the O18 scene the selected plan ends 2.3 m behind Base at 4 s. Its displayed ePDMS increases from 0.0 to 100.0.}\label{fig:supp_routed_bank_05}
\end{minipage}\par
\clearpage

\noindent\begin{minipage}{\textwidth}\centering
\includegraphics[width=\linewidth]{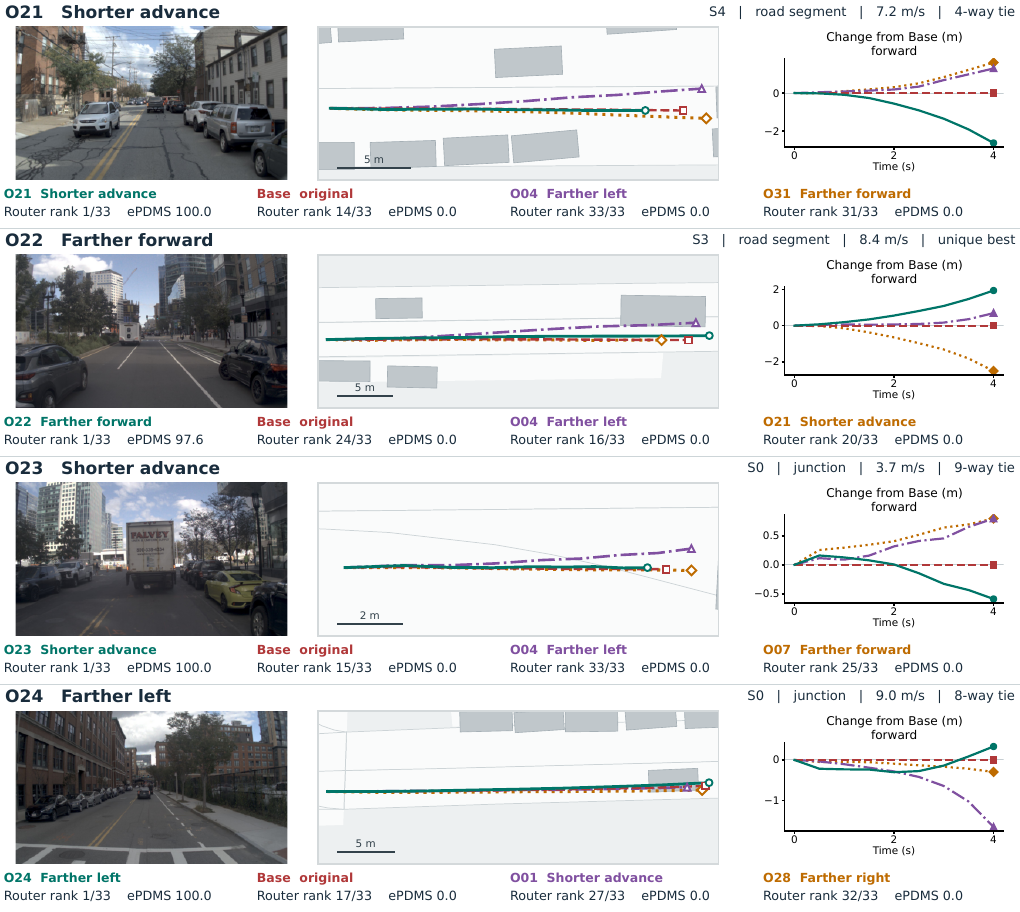}
\captionsetup{hypcap=false}\captionof{figure}{\textbf{Routed repairs, O21--O24.} In the O22 scene the selected plan ends 1.9 m ahead of Base at 4 s. Its displayed ePDMS increases from 0.0 to 97.6.}\label{fig:supp_routed_bank_06}
\end{minipage}\par
\clearpage

\noindent\begin{minipage}{\textwidth}\centering
\includegraphics[width=\linewidth]{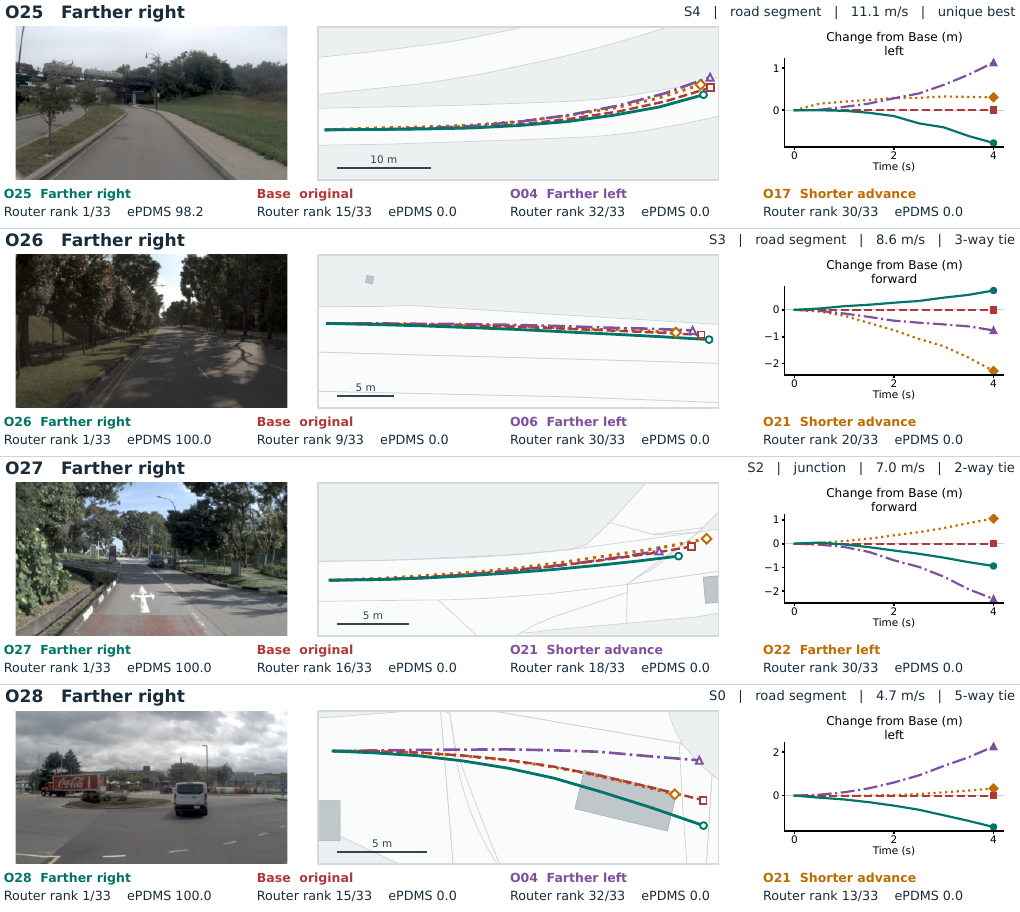}
\captionsetup{hypcap=false}\captionof{figure}{\textbf{Routed repairs, O25--O28.} In the O28 scene the selected plan ends 1.4 m to the right of Base at 4 s. Its displayed ePDMS increases from 0.0 to 100.0.}\label{fig:supp_routed_bank_07}
\end{minipage}\par
\clearpage

\noindent\begin{minipage}{\textwidth}\centering
\includegraphics[width=\linewidth]{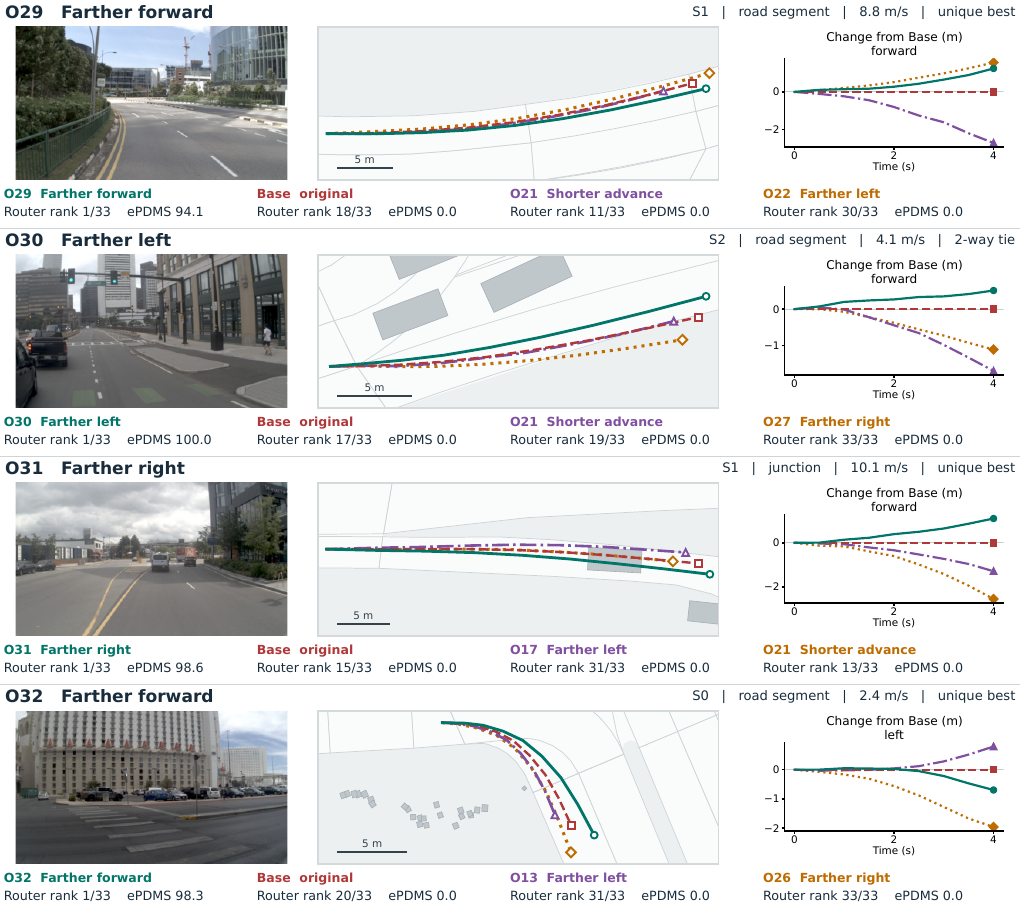}
\captionsetup{hypcap=false}\captionof{figure}{\textbf{Routed repairs, O29--O32.} In the O31 scene the selected plan ends 1.1 m to the right of Base at 4 s. Its displayed ePDMS increases from 0.0 to 98.6.}\label{fig:supp_routed_bank_08}
\end{minipage}\par
\clearpage

\noindent\begin{minipage}{\textwidth}\centering
\includegraphics[width=\linewidth]{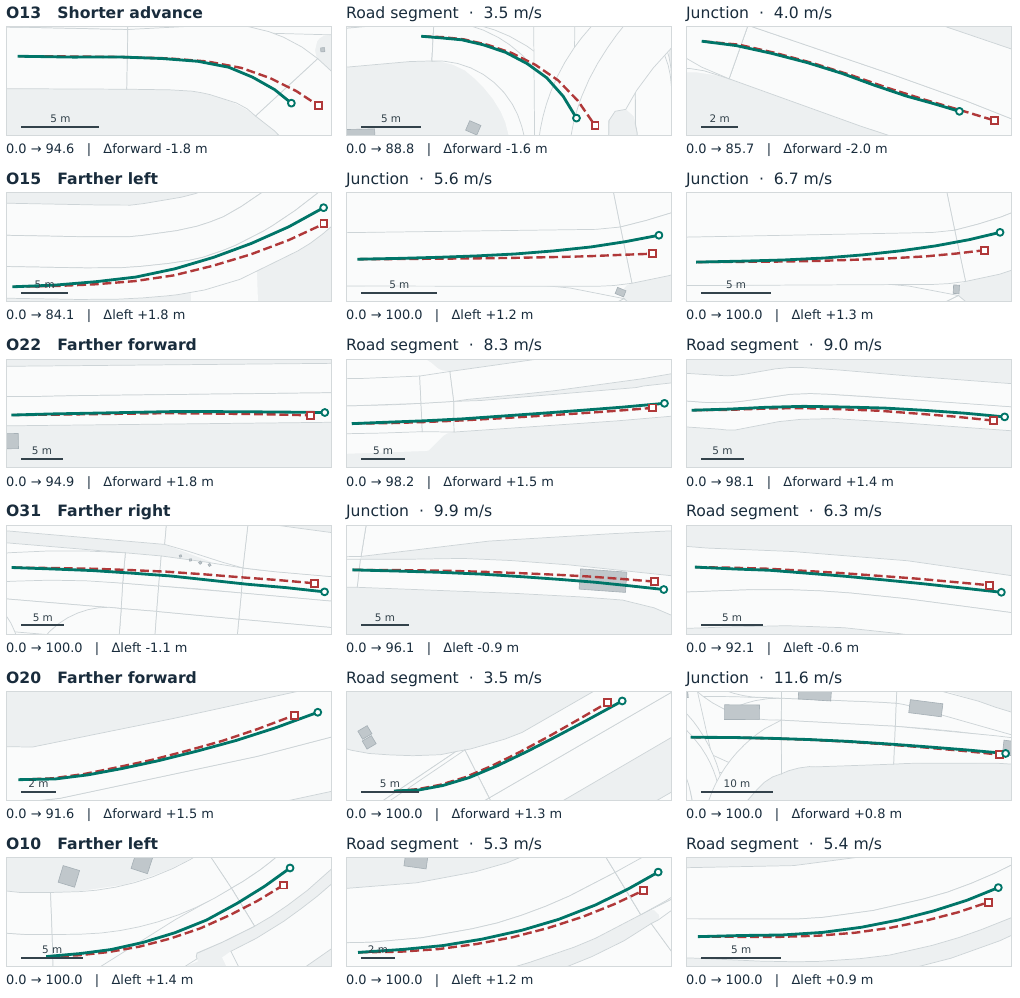}
\captionsetup{hypcap=false}\captionof{figure}{\textbf{Cross-scene reuse.} All 18 selected repairs attain the maximum five-stream mean ePDMS among the 33 candidates. Dashed red paths and squares show Base, and teal paths and circles show the repair. Labels give Base and repaired ePDMS on the displayed stream and the change in forward or left displacement at 4\,s.}\label{fig:supp_cross_scene}
\end{minipage}\par
\clearpage

\noindent\begin{minipage}{\textwidth}\centering
\includegraphics[width=\linewidth]{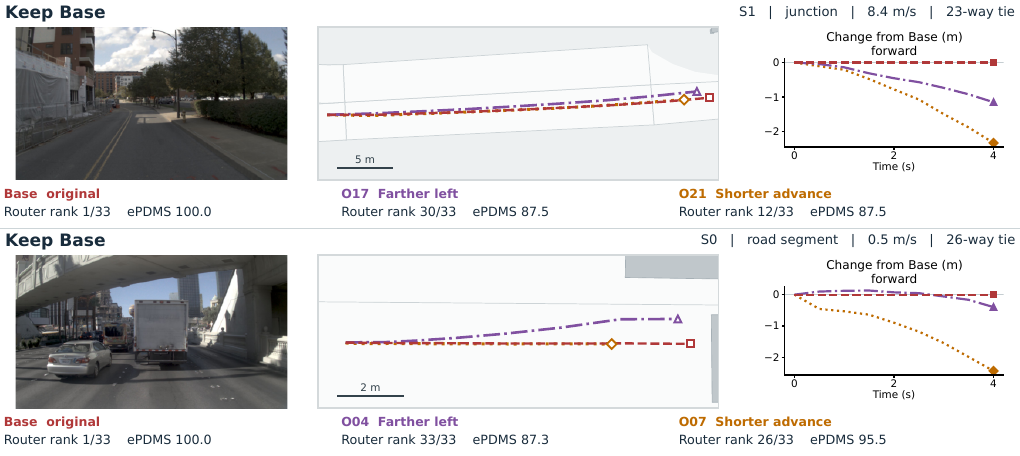}
\captionsetup{hypcap=false}\captionof{figure}{\textbf{Identity selections.} RPR ranks Base first in both scenes. Base achieves 100 ePDMS and shares the best five-stream mean with other candidates. In the first scene both displayed repairs score 87.5. In the second, the alternatives score 87.3 and 95.5. Each panel reports the router rank and measured ePDMS for all three plans.}\label{fig:supp_identity}
\end{minipage}\par
\vspace{14pt}

\noindent\begin{minipage}{\textwidth}\centering
\includegraphics[width=\linewidth]{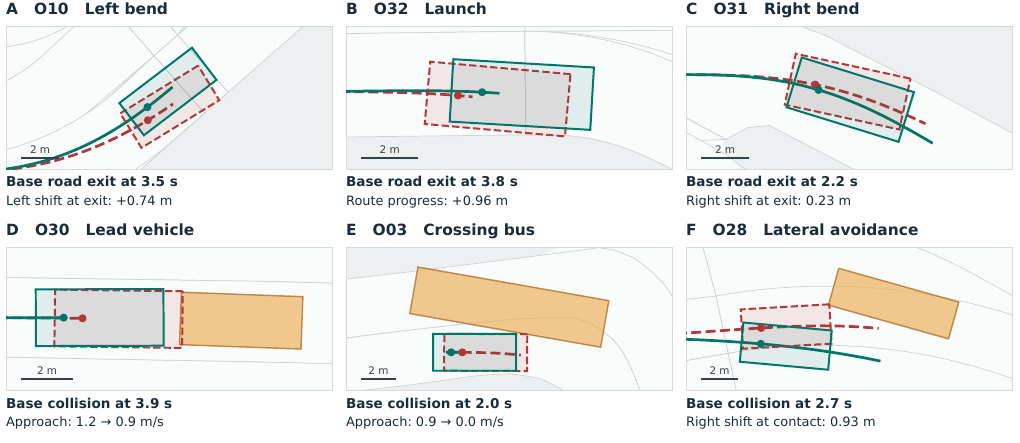}
\captionsetup{hypcap=false}\captionof{figure}{\textbf{The six repairs in Fig.~\ref{fig:operator_repair_cases} at the first Base failure.} Footprints mark Base (dashed red) and repair (teal) at the same instant in 10\,Hz simulation. Amber marks the actor contacted by Base. A and C shift into the bend and retain road compliance. B gains 0.96\,m of route progress over the rollout. D approaches the lead vehicle more slowly, and E nearly stops for the crossing bus. Speeds use the preceding 0.5\,s. In F, O28 passes 0.93\,m farther right at the time of Base contact. The repaired rollouts retain both road compliance and the no-at-fault collision score.}\label{fig:supp_critical_events}
\end{minipage}\par
\clearpage
\twocolumn

\FloatBarrier
\section{Hyperparameter Configurations}
\label{sec:appendix_sensitivity}
\label{sec:appendix_hyperparameters}

\subsection{Default Configurations}
\label{sec:supp_default_config}

Table~\ref{tab:supp_default_config} summarizes the two ReCogDrive systems used in the main comparisons. Each frozen policy has its own repair pairs, operator bank, preview, and router. Both use 85,813 training scenes, 17,475 validation scenes, and 12,146 test scenes. The detailed settings below describe these ReCogDrive configurations.

\begin{table}[!htbp]
\centering
\caption{\textbf{Default repair configurations.} Both systems use one front camera and include identity in addition to the $K$ repair operators.}
\label{tab:supp_default_config}
\small
\setlength{\tabcolsep}{3pt}
\renewcommand{\arraystretch}{1.13}
\begin{tabularx}{\linewidth}{@{}>{\raggedright\arraybackslash}Xcc@{}}
\toprule
Setting & IL / v2 & RL / v1 \\
\midrule
Accepted repair pairs & 2,386 & 1,807 \\
Representation width $d$ & 384 & 384 \\
Subspace dimension $r$ & 48 & 48 \\
Repair operators $K$ & 32 & 32 \\
Translation / MLP operators & 32 / 0 & 20 / 12 \\
Relative strength $\lambda$ & 1.0 & 1.5 \\
Repair RMS reference $D_0$ & 0.213362 & 0.248846 \\
Preview / full decoding steps & 3 / 5 & 3 / 5 \\
Future waypoints & $8\times3$ & $8\times3$ \\
Action-noise streams & 5 & 5 \\
\bottomrule
\end{tabularx}
\end{table}

\paragraph{Repair search and bank fitting.}
For v2 discovery, each scene is searched at relative budgets $\epsilon\in\{0.005,0.02,0.1\}$. Each budget uses 24 Adam updates from zero and retains candidates every four updates, including initialization. Unqualified scenes receive 40 additional updates from their best candidate under each budget. With $R_i=\epsilon\|Z_{i,\mathrm{valid}}^-\|_F/\sqrt{\mathbf1^\top m_i}$, the initial learning rate is $\max(0.25R_i/\sqrt d,10^{-6})$, and the continuation uses coefficient 0.125. The offset is projected onto its budget after every update. Spherical $K$-means uses 20 restarts, at most 300 iterations, and relative objective tolerance $10^{-6}$.

For the v1 conditional operators, the MLP has widths $48\!\to\!96\!\to\!48$, a tanh activation, and a zero-initialized final layer. It is fitted for 2,000 AdamW updates with batch size 128, learning rate $10^{-3}$, weight decay 0.01, and gradient-norm clipping at 1. Translation and MLP forms are compared within five training-session folds for each cluster.

\begin{table}[!htbp]
\centering
\caption{\textbf{Fixed routing-utility coefficients.} The entries follow the component order shown in the header. On v1, DDC remains supervised although its utility coefficient is zero.}
\label{tab:supp_utility_config}
\small
\setlength{\tabcolsep}{4pt}
\renewcommand{\arraystretch}{1.1}
\begin{tabular}{@{}lcc@{}}
\toprule
Benchmark & $\alpha$: NC, DAC, DDC & $\beta$: TTC, EP, C \\
\midrule
NAVSIM v1 & $(1,1,0)$ & $(5,5,2)$ \\
NAVSIM v2 & $(10,13,6)$ & $(14,15,2)$ \\
\bottomrule
\end{tabular}
\end{table}

\newpage
\subsection{Auxiliary Training}
\label{sec:supp_training_config}

Table~\ref{tab:supp_training_config} gives the optimization settings. Preview training covers 32,768 training scenes, including difficult and normally handled scenes; router training uses all 85,813 training scenes. The preview's two-epoch cosine schedule restarts the optimizer at epochs 1 and 3, while the router uses one four-epoch cosine schedule. Both decay to 10\% of their initial learning rates.

\begin{table}[!htbp]
\centering
\caption{\textbf{Preview and router training settings.} Parameter counts refer to the two auxiliary training stages shown. Both stages use AdamW and gradient-norm clipping at 1.}
\label{tab:supp_training_config}
\small
\setlength{\tabcolsep}{3pt}
\renewcommand{\arraystretch}{1.13}
\begin{tabularx}{\linewidth}{@{}>{\raggedright\arraybackslash}Xcc@{}}
\toprule
Setting & Preview DiT & Repair Router \\
\midrule
Training scenes & 32,768 & 85,813 \\
Epochs & 4 & 4 \\
Global batch size & 32 & 64 \\
Optimizer updates & 4,096 & 5,364 \\
Main learning rate & $10^{-5}$ & $10^{-5}$ \\
Component-head rate & --- & $3\times10^{-5}$ \\
Weight decay & $10^{-4}$ & $10^{-4}$ \\
Cosine cycle length & 2 epochs & 4 epochs \\
Trainable parameters & 33.74M & 5.80M \\
\bottomrule
\end{tabularx}
\end{table}

The three training repeats are denoted Seed 1, Seed 2, and Seed 3; Seed 2 is the main IL/v2 run. A1, A2, B1, B2, and B3 each use three independent randomized constructions or selections. Trained control networks share the main run's training seed.

\clearpage
\subsection{Bank Capacity, Subspace, and Repair Strength}
\label{sec:supp_sensitivity_detail}

\begin{figure}[htbp]
\centering
\includegraphics[width=\linewidth]{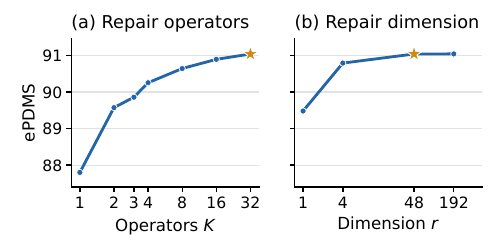}
\caption{\textbf{Repair-bank sensitivity on IL/v2.}
(a) Increasing the number of operators improves the point estimates,
with smaller gains at larger $K$.
(b) The default $r=48$ matches $r=192$ to two decimal places.
Stars mark the default $K=32$, $r=48$ configuration; each sweep keeps
the other quantity fixed. Curves show single-run point estimates.}
\label{fig:exp_sensitivity}
\end{figure}

\paragraph{Number of repair operators.}
With $r=48$, increasing $K$ from 1 to 4, 8, 16, and 32 raises ePDMS from 87.80 to 90.25, 90.64, 90.89, and 91.04, respectively. Identity is included in every configuration. A single input-conditioned repair MLP reaches 88.37 or 88.42 with hidden width 256 or 512 at strength $\lambda=2$. The multi-operator bank therefore captures useful correction modes beyond the tested single-mapping alternatives. The pair-count study in Table~\ref{tab:exp_pair_data} complements this result: with $K=32$, 597 accepted pairs already reach 91.04, showing that these modes can be consolidated from a subset of the discovered repairs.

\newpage
\paragraph{Shared subspace dimensionality.}
With $K=32$ fixed, very small subspaces restrict the diversity of repair directions the bank can represent: ePDMS is 89.48 at $r=1$ and 90.79 at $r=4$ (Fig.~\ref{fig:exp_sensitivity}). Increasing the dimension to $r=48$ raises performance to 91.04, matching $r=192$ at the reported precision. We therefore use $r=48$ to balance expressiveness and compactness: it provides sufficient capacity for the shared corrections while representing them with fewer coordinates within the original $d=384$ feature space.

\paragraph{Intervention strength.}
Using the same 32 directions, halving the bank strength to $\lambda=0.5$ and retraining its matched preview and router yields 90.44 ePDMS and a 40.63-point failure gain. The default $\lambda=1$ reaches 91.04 and 47.87, respectively. The calibrated amplitude therefore enables stronger recovery while the router selects which scenes benefit from intervention. Together, the capacity, rank, and strength analyses support a diverse bank of compact, sufficiently expressive repairs.
\FloatBarrier

\end{document}